\documentclass[11pt]{article}

\PassOptionsToPackage{table}{xcolor}
\usepackage[preprint]{acl}

\usepackage{microtype}
\usepackage{booktabs}
\usepackage{placeins}
\usepackage{graphicx}   %

\usepackage{tabularx}
\usepackage{array}
\usepackage{colortbl}\usepackage{tikz}

\usepackage{multirow}
\usepackage{amsmath}
\usepackage{amssymb}
\usepackage{amsthm}
\newtheorem{theorem}{Theorem}
\newtheorem{lemma}{Lemma}
\newtheorem{proposition}{Proposition}

\theoremstyle{remark}
\newtheorem{remark}{Remark}
\usepackage{algorithm}
\usepackage{algpseudocode}
\usepackage{times}
\usepackage{latexsym}
\usepackage[T1]{fontenc}
\usepackage[utf8]{inputenc}

\title{MambaMolt: Low-Rank Recurrent State Truncation with Iterative SVD Update for Memory-Efficient Hybrid Mamba Inference}

\author{
  \textbf{Woojin Hyun}\textsuperscript{1} \quad
  \textbf{Yongwoo Lee}\textsuperscript{2} \quad
  \textbf{Sangjin Kim}\textsuperscript{1,\dag} \\
  \textsuperscript{1}Department of EECS, Gwangju Institute of Science and Technology (GIST), Korea \\
  \textsuperscript{2}Department of EECS, Daegu Gyeongbuk Institute of Science and Technology (DGIST), Korea \\
  {\small\texttt{artvill0807@gm.gist.ac.kr} \quad \texttt{yongwoo@dgist.ac.kr} \quad \texttt{sangjinkim@gist.ac.kr}}
}

\begin{document}
\raggedbottom %
\predisplaypenalty=0 \displaywidowpenalty=0 \widowpenalty=150 \clubpenalty=150
\makeatletter\@clubpenalty=150\makeatother
\setlength{\parskip}{0pt}
\makeatletter
\makeatother

\maketitle
\begingroup\renewcommand\thefootnote{}\footnotetext{\textsuperscript{\dag}Corresponding author.}\endgroup
\begin{abstract}
Hybrid language models reduce KV cache growth through recurrent layers, yet per-request recurrent states can dominate GPU memory in large-batch serving. State quantization reduces storage but can discard small updates through repeated rounding. We observe that recurrent state energy concentrates in a few singular directions that evolve during decoding, and that singular values alone do not fully capture their importance for future outputs. We propose \textbf{MambaMolt}, which exploits scalar decay and rank-one writes to update low-rank factors through incremental SVD without dense reconstruction. \textbf{Readout-Weighted Truncation (RWT)} incorporates future readout importance when enabled by model-level calibration, while \textbf{Head-Wise Rank Calibration (HRC)} allocates ranks according to head sensitivity. We combine numerical stabilization with mixed-precision factor storage and implement \textbf{readout-first kernel fusion} to reduce decoding overhead. With HRC at mean rank 4 for Mamba-2 hybrids and 8 for Qwen3.5, MambaMolt requires 1.3--2.0 effective bits per state element across four hybrids. On three hybrids, 64K retrieval and four-task average reasoning accuracy remain within 0.25 and 2.0 percentage points of FP32-state Dense, respectively. At mean rank 4, MambaMolt achieves up to 1.62$\times$ matched-batch decoding speedup on Nemotron Nano 9B v2 and 2.59$\times$ peak throughput on Nemotron 3 Super 120B (efficiency only), both over FP16-state Dense. Code: \url{https://github.com/artvill040807-ux/MambaMolt_Code}.
\end{abstract}

\section{Introduction}

\begin{figure}[!t]
    \centering
    \includegraphics[width=\columnwidth]{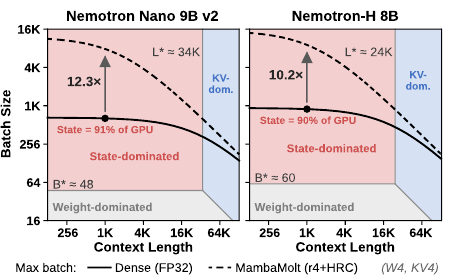}
    \caption{GPU memory regimes with 4-bit weights and 4-bit KV caches. At 1K tokens, FP32 states account for an estimated 90--91\% of GPU memory at the dense batch limit. MambaMolt (r4+HRC) raises the estimated maximum batch size by 10.2--12.3$\times$ over FP32 Dense.}
    \label{fig:bottleneck} %
\end{figure}

Mamba-based hybrid language models interleave attention and state space model (SSM) layers to retain recall capabilities while reducing inference costs \citep{lieber2024jamba,nemotronh2025,nemotronnano2_2025}. Reducing the number of attention layers limits KV cache growth with context length. However, recurrent states must be stored separately for each request, making their total memory footprint proportional to the number of concurrent requests. As weight and KV cache quantization reduce other memory costs, recurrent states can become the dominant memory bottleneck in large-batch serving, particularly for contexts up to 24K--34K tokens (Figure~\ref{fig:bottleneck}).

\begin{figure*}[t]
    \centering
    \includegraphics[width=\textwidth]{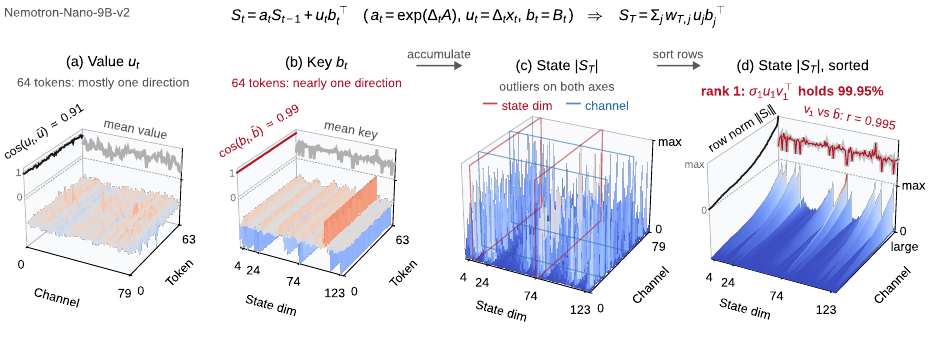}
    \caption{Shared write directions in one Mamba-2 head (Nemotron Nano 9B v2, layer 13, head 111). Over the 64 tokens shown, (a) values and (b) keys each stay close to their respective mean directions. (c) State magnitudes after 2,048 WikiText-2 tokens. (d) The same state with rows sorted by norm. Its leading singular component captures 99.95\% of the energy.}
    \label{fig:statemap}
\end{figure*}

State quantization lowers the precision of recurrent states \citep{qmamba2025,preservingupdates2026,stepquant2026}, but repeated rounding can discard small writes before they accumulate. We observe that recurrent state energy concentrates in a few singular directions. This concentration is associated with successive rank-one writes sharing common key or value directions (Figures~\ref{fig:statemap} and~\ref{fig:lowrank}, Appendix~\ref{app:lowrank}), suggesting that recurrent states can be compressed through low-rank approximation. While low-rank weight decompositions can be computed offline \citep{sevedo2026}, recurrent states evolve throughout decoding. SketchSSM \citep{sketchssm2026} uses a fixed basis for readout but retains the full state. Storing only components within a fixed subspace risks losing new information as singular subspaces evolve during decoding. Even with an evolving basis, retaining the largest singular components does not guarantee the smallest output error. Moreover, the benefit of additional rank varies across heads (Section~\ref{sec:mot-lowrank}).

We propose \textbf{MambaMolt}, which maintains each head's recurrent state as low-rank factors throughout decoding. Exploiting scalar decay and rank-one writes in Mamba-2 and Gated DeltaNet (GDN), we adapt an \textbf{incremental SVD update} from \citet{brand2006} on a $(k{+}1)\times(k{+}1)$ core without dense state reconstruction. \textbf{Readout-Weighted Truncation (RWT)} uses a head-specific metric to account for future readouts and is enabled through model-level calibration. We stabilize repeated updates through conditional reorthogonalization, numerical zeroing, and mixed-precision storage with stochastic rounding. \textbf{Head-Wise Rank Calibration (HRC)} adapts the loss-sensitive score of SketchSSM to allocate ranks under a fixed memory budget. Our \textbf{fused readout-first kernels} compute outputs before truncation, avoiding current-step truncation error while allowing factor updates to overlap with subsequent layers. A \textbf{parallel core SVD} reduces HRC's high-rank overhead.

MambaMolt reduces recurrent state storage to 1.3--2.0 effective bits per element across four hybrids while largely preserving model quality. At mean rank two, Nemotron Nano and Nemotron-H retain average reasoning accuracy within 1.6 and 3.9 percentage points of FP32 Dense at 0.66 and 0.76 bits, respectively, while Qwen3.5 loses 22.3 at 0.50 bits (Section~\ref{sec:eval-long}). On Nemotron 3 Super 120B (efficiency only), MambaMolt at mean rank four supports 6.16$\times$ as many concurrent requests as FP16 Dense at 2K with the same memory.

Our contributions are:
\begin{itemize}
\setlength{\itemsep}{0pt}
\item \textbf{Analysis.} We link spectral concentration in recurrent states to shared write directions. We show that dominant subspaces evolve, singular values alone do not determine readout importance, and rank sensitivity varies across heads (Section~\ref{sec:motivation}, Appendix~\ref{app:state-analysis}).
\item \textbf{Algorithm.} MambaMolt allocates head-wise ranks under a fixed budget and updates mixed-precision factors via incremental SVD with optional readout weighting (Section~\ref{sec:method}).
\item \textbf{System.} We reduce update overhead through fused readout-first kernels and parallel core SVDs for Mamba-2 and GDN in vLLM~\citep{vllm2023} (Sections~\ref{sec:kernels} and~\ref{sec:eval}).
\end{itemize}

\section{Related Work}
\paragraph{State space and hybrid models.} Selective SSMs and gated linear attention models maintain fixed-size recurrent states \citep{gu2023mamba,mamba2_2024,gdn2025}. To improve exact recall \citep{jelassi2024repeat,arora2024zoology}, hybrid models interleave recurrent and attention layers while limiting KV cache growth \citep{waleffe2024empirical,lieber2024jamba}.

\paragraph{State quantization.} Q-Mamba \citep{qmamba2025} and STEPQuant \citep{stepquant2026} compress recurrent states through axis-wise quantization. Preserving Updates (PU; \citealp{preservingupdates2026}) mitigates rounding errors through a low-rank bypass and directional rounding. Recent work mitigates rounding errors in dense recurrent states through stochastic rounding \citep{nemotronsuper2026,weng2026rounding,qin2026stall} and deterministic dithering \citep{khilar2026dither}, or allocates bits with Gramians \citep{chen2026lowbit}.

\paragraph{Structural state compression.} GHOST \citep{ghost2026} and QR-based pruning \citep{drrqr2026} remove a fixed subset of state dimensions. SketchSSM \citep{sketchssm2026} approximates readout using a fixed basis while retaining the full state. BASS \citep{bass2026} retains fixed balanced subspaces selected using the Hankel spectrum. Concurrent work, SinkState \citep{sinkstate2026}, performs buffered SVD updates with asynchronous CPU consolidation. MambaMolt updates low-rank factors directly on the GPU at every decoding step under a fixed memory budget. Whereas GHOST, BASS, and SketchSSM fix output-aware channels or subspaces offline, RWT uses an offline-calibrated readout metric to weight each online truncation of the evolving basis.

\section{Motivation}
\label{sec:motivation}

\subsection{When Does the State Dominate Memory?}
\label{sec:mot-memory}
Recurrent state memory is fixed per request, while KV caches grow with context length $L$. The per-request footprint and estimated maximum batch size are%
{%
\begin{gather}
M_{\mathrm{req}}(L) = S_{\mathrm{state}} + L \cdot s_{\mathrm{kv}} \label{eq:mem}\\
B_{\max}(L) = \frac{\rho M - W - M_{\mathrm{ws}}}{M_{\mathrm{req}}(L)} \label{eq:bmax}
\end{gather}}%
where $S_{\mathrm{state}}$ includes recurrent and convolution caches, $s_{\mathrm{kv}}$ denotes per-token KV storage, and $\rho M$, $W$, and $M_{\mathrm{ws}}$ denote usable GPU memory, weight memory, and workspace, respectively.

For batch size $B$, recurrent states exceed both weights and KV caches when $B > B^* = W/S_{\mathrm{state}}$ and $L < L^* = S_{\mathrm{state}}/s_{\mathrm{kv}}$. With W4/KV4 and FP32 states, they are 48--60 requests and 24K--34K tokens, respectively (Figure~\ref{fig:bottleneck}).

\subsection{Properties of Recurrent State Subspaces}
\label{sec:mot-lowrank}
\begin{figure}[t]
    \centering
    \includegraphics[width=\columnwidth]{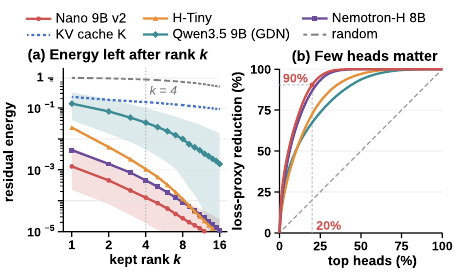}
    \caption{State compressibility and head sensitivity. (a) Residual energy fraction at rank $k$, $e_k=\sum_{i>k}\sigma_i^2/\sum_i\sigma_i^2$. Lines show medians and bands show interquartile ranges. (b) Cumulative share of the loss-proxy reduction as rank increases from 1 to 15, with heads ordered by decreasing gain.}
    \label{fig:lowrank}
\end{figure}
\paragraph{Spectral concentration.} A few singular components capture most state energy \citep{staterank2026,drrqr2026}. At rank four, median residual energy is $10^{-4}$--$10^{-3}$ for the three Mamba-2 hybrids and a few percent for Qwen3.5 9B, versus approximately $10^{-1}$ for attention keys (Figure~\ref{fig:lowrank}(a)). While Q-Mamba \citep{qmamba2025} reports a rank-one structure in state variance, this alone does not explain the spectral concentration of individual states. Successive writes in a Nano head share similar key and value directions (Figure~\ref{fig:statemap}). If either is identical across writes, their sum has rank at most one. Across five Mamba-2 checkpoints, randomizing either direction reduces the median top-one energy share, while removing decay has little effect (Table~\ref{tab:rankcause}, Appendix~\ref{app:lowrank}), supporting the role of shared directions.

\begin{figure*}[t]
    \centering
    \includegraphics[width=\textwidth]{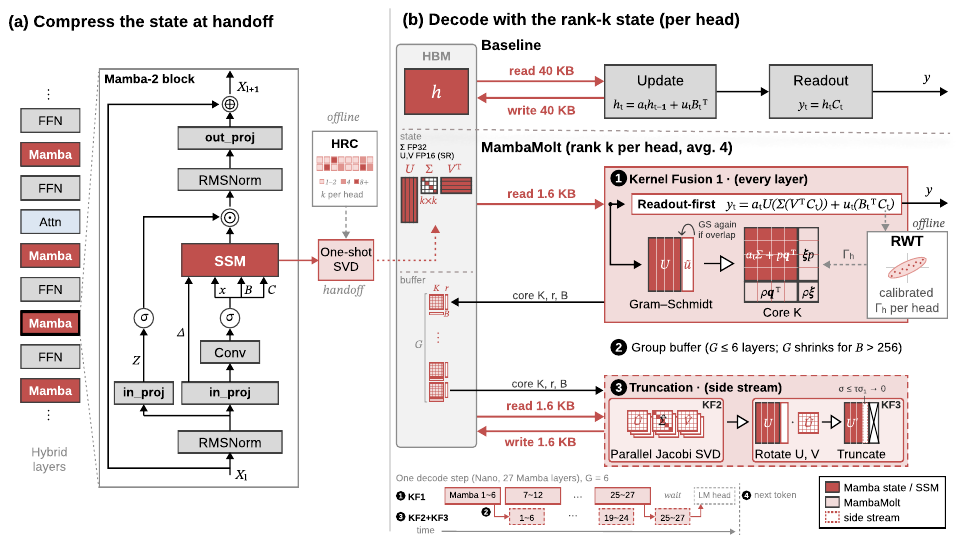}
    \caption{Execution flow of MambaMolt. (a) At handoff, each head's state is compressed to rank $k_h$, set offline by HRC. (b) KF1 computes the output before truncation (1). After buffering across layers (2), KF2 and KF3 update the factors on a side stream (3). Here $u_t=\Delta_t x_t$. In $K$, $(p,\rho)$ and $(q,\xi)$ denote the value- and key-side projections and residual norms, respectively. When enabled, RWT changes how $q$ and $\xi$ are computed.}
    \label{fig:overview}
\end{figure*}

\paragraph{Subspace evolution.} Recurrent states can remain low-rank even as their dominant singular subspaces evolve. New writes can introduce directions outside the retained subspace, while decay attenuates earlier contributions. In Nano 9B v2, the overlap between rank-four right singular subspaces 16 tokens apart falls below 50\% in roughly one-third of head instances (Figure~\ref{fig:drift}(a)). This drift limits the accuracy of fixed bases. At 8K, a rank-four basis fixed at token 128 incurs 24.4\% relative state error, compared with 0.8\% for MambaMolt at the same uniform rank (Figure~\ref{fig:drift}(b)). These results motivate per-token basis updates.
\paragraph{Readout importance.} Retaining the largest singular values minimizes state reconstruction error but does not necessarily minimize output error \citep{bass2026}. For a state $S=\sum_i\sigma_i u_i v_i^\top$ and a readout vector $c$, discarding the $i$-th singular component induces squared output error
\begin{equation}
\|\Delta o_i\|_2^2=\sigma_i^2(v_i^\top c)^2.
\label{eq:readout-importance}
\end{equation}
Thus, a smaller singular component can contribute more to the output than a larger one. Across ten models, weighting truncation by future readout importance reduces output error by 9.5--16.5\% despite increasing state reconstruction error by 4.3--40.5\% in FP64 (Appendix~\ref{app:readout}). Truncation should therefore account for future readout importance (Section~\ref{sec:rwt}).

\paragraph{Head-wise rank sensitivity.} The benefit of increasing rank varies across heads. Across four hybrids, the top 20\% of heads account for 67.3--90.3\% of the loss-proxy reduction from rank 1 to 15 (Figure~\ref{fig:lowrank}(b)). Similar differences in head importance underlie head-wise KV cache allocation \citep{adakv2025,headkv2025,duoattention2025}. This motivates allocating ranks across heads under a fixed memory budget (Section~\ref{sec:shed}).

\section{MambaMolt}
\label{sec:method}

\subsection{Overview}
\label{sec:overview}
After dense prefill, MambaMolt compresses each head's state to an offline-calibrated rank (Figure~\ref{fig:overview}(a)). At each step, it computes the output before truncation and updates the low-rank factors for the next token via incremental SVD without dense reconstruction (Figure~\ref{fig:overview}(b)).

\subsection{Incremental Low-Rank State Update}
\label{sec:update}
Both Mamba-2 and GDN follow a recurrence with scalar decay $a_t$, a rank-one write $u_tb_t^\top$, and a linear readout parameterized by $c_t$:
\begin{equation}
S_t = a_t S_{t-1} + u_t b_t^{\top}, \qquad o_t = S_t c_t
\label{eq:rec}
\end{equation}
Here, $S_t\in\mathbb{R}^{P\times N}$, $u_t\in\mathbb{R}^{P}$, and $b_t,c_t\in\mathbb{R}^{N}$ denote the state, value-side write vector, key, and readout vector, respectively. Algorithm~\ref{alg:decode} specifies the write for each architecture. In GDN, the state-dependent write is computed directly from the previous factors. MambaMolt approximates $S_{t-1}$ by $\hat S_{t-1}=U\Sigma V^\top$, where $U\in\mathbb{R}^{P\times k}$ and $V\in\mathbb{R}^{N\times k}$ have orthonormal columns and $\Sigma\in\mathbb{R}^{k\times k}$ is diagonal. Scalar decay preserves the rank bound, and each write adds at most one. We thus update the factors through a $(k+1)\times(k+1)$ core using incremental SVD \citep{brand2006}.

\paragraph{Update.} Apply decay and the new write to the previous approximation.
\begin{equation}
M_t =
\underbrace{a_t\,U\Sigma V^{\top}}_{\text{Rank }\leq k}
+
\underbrace{u_t b_t^{\top}}_{\text{Rank }\leq 1}
\label{eq:target}
\end{equation}
We compute the output $\hat o_t=M_tc_t$ directly from the factors before truncation, so the current truncation can affect only future outputs. The factor update consists of four steps.

\noindent\textbf{\textit{(i) Projection.}}
\begin{equation}
\begin{aligned}
p_u &= U^{\top}u_t, & r_u &= u_t - U p_u,\\
p_b &= V^{\top}b_t, & r_b &= b_t - V p_b
\end{aligned}
\label{eq:project}
\end{equation}
\textbf{\textit{(ii) Core.}} Let $q_x=r_x/\lVert r_x\rVert$ for $x\in\{u,b\}$, omitting zero-residual directions.
\begin{equation}\begin{gathered}
M_t=[U\;q_u]\,K_t\,[V\;q_b]^{\top}, \\
K_t=\begin{bmatrix} a_t\Sigma & 0\\ 0 & 0\end{bmatrix}
+\begin{bmatrix} p_u\\ \lVert r_u\rVert\end{bmatrix}
 \begin{bmatrix} p_b\\ \lVert r_b\rVert\end{bmatrix}^{\!\top}
\end{gathered}
\label{eq:core}
\end{equation}
\textbf{\textit{(iii) Core SVD.}} $K_t=\tilde U\tilde\Sigma\tilde V^{\top}$ (six Jacobi sweeps).\\
\textbf{\textit{(iv) Truncation.}} Keep the top $k$ triplets ($\cdot_k$):
\begin{equation}
U \leftarrow [U\;q_u]\tilde U_k,\;\; V \leftarrow [V\;q_b]\tilde V_k,\;\; \Sigma \leftarrow \tilde\Sigma_k
\label{eq:rotate}
\end{equation}
Each update costs $O(k^2(P+N)+k^3)$, compared with $O(P^2N)$ for a dense SVD when $P\leq N$.

With orthonormal bases, an exact core SVD yields a best rank-$k$ Frobenius approximation to $M_t$ \citep{eckartyoung1936}. Under the assumptions in Appendix~\ref{app:error}, accumulated truncation error is bounded independently of decoding length.

\subsection{Readout-Weighted Truncation (RWT)}
\label{sec:rwt}
As shown in Section~\ref{sec:mot-lowrank}, minimizing state reconstruction error does not necessarily minimize output error. RWT therefore assigns greater weight to key directions that contribute more to future outputs. We capture this through a positive-definite matrix $\Gamma_h$ for each head and minimize
\begin{equation}
\min_{\operatorname{rank}(X)\leq k}\left\|(M_t-X)\Gamma_h^{1/2}\right\|_F^2.
\label{eq:rwt-obj}
\end{equation}
We estimate $\Gamma_h$ from calibration data by weighting future squared output errors inversely to their reference output energy (Appendix~\ref{app:method}). Setting $\Gamma_h=I$ recovers Section~\ref{sec:update}.
Equation~\eqref{eq:rwt-obj} is equivalent to ordinary low-rank approximation of the transformed state $M_t\Gamma_h^{1/2}$. In this space, the key basis becomes $\Gamma_h^{1/2}V$, whose orthonormality requires $V^\top\Gamma_hV=I$ on active columns \citep{fareed2018incremental}. We initialize $V$ accordingly at handoff (Appendix~\ref{app:method}). Only the key-side operations in steps (i) and (ii) change. 

\noindent\textbf{\textit{(i$_w$) Weighted projection.}}
\begin{equation}
z=\Gamma_h b_t,\quad p_b=V^\top z,\quad r_b=b_t-Vp_b.
\label{eq:rwt-proj}
\end{equation}
\textbf{\textit{(ii$_w$) Weighted residual norm.}}
\begin{equation}
\rho_b^2=r_b^\top\Gamma_h r_b=r_b^\top z,\quad q_b=r_b/\rho_b.
\label{eq:rwt-norm}
\end{equation}
Weighted orthogonality ($V^\top\Gamma_h r_b=0$) allows us to reuse $z$, requiring only one additional matrix--vector product per head per step. We substitute $\rho_b$ for $\lVert r_b\rVert$ in Eq.~\eqref{eq:core}, with spectral clamping and residual suppression for stability (Appendix~\ref{app:rwt}).
Despite these safeguards, storing $V$ in FP16 can degrade weighted orthogonality, so the FP64 gains (Section~\ref{sec:mot-lowrank}) do not always persist. We therefore enable RWT per model only when output error decreases and the unstable-head rate rises by at most one percentage point. Despite lower output error on Nemotron-H, H-Tiny, and Granite-4.0-H-1B, we disable RWT on all five Mamba-2 hybrids because their unstable-head rates rise by 1.3--3.8 points (Table~\ref{tab:rwt-calib}).

\begin{table*}[!t]
\centering
\footnotesize
\setlength{\tabcolsep}{3pt}
\renewcommand{\arraystretch}{1.1}
\begin{tabular}{@{}p{4.15cm}@{\hspace{3pt}}>{\raggedright\arraybackslash}p{1.4cm}*{2}{>{\centering\arraybackslash}p{\dimexpr(\textwidth-5.55cm-10\tabcolsep-33pt)/8\relax}}@{\hspace{10pt}}*{2}{>{\centering\arraybackslash}p{\dimexpr(\textwidth-5.55cm-10\tabcolsep-33pt)/8\relax}}@{\hspace{10pt}}*{2}{>{\centering\arraybackslash}p{\dimexpr(\textwidth-5.55cm-10\tabcolsep-33pt)/8\relax}}@{\hspace{10pt}}*{2}{>{\centering\arraybackslash}p{\dimexpr(\textwidth-5.55cm-10\tabcolsep-33pt)/8\relax}}@{}}
\toprule
 & & \multicolumn{4}{c}{Nano 9B v2 (Mamba-2)} & \multicolumn{4}{c}{Qwen3.5 9B (Gated DeltaNet)$^{\ddagger}$} \\
\cmidrule(lr){3-6}
\cmidrule(lr){7-10}
 & & \multicolumn{2}{c}{WikiText-2} & \multicolumn{2}{c}{C4} & \multicolumn{2}{c}{WikiText-2} & \multicolumn{2}{c}{C4} \\
\cmidrule(lr){3-4}
\cmidrule(lr){5-6}
\cmidrule(lr){7-8}
\cmidrule(lr){9-10}
Method & Eff.\ bits$^{\dagger}$ & 2K & 20K & 2K & 20K & 2K & 20K & 2K & 20K \\
\midrule
Dense (FP32) & 32 & 8.279 & 6.971 & 12.654 & 11.654 & 9.219 & 7.987 & 12.555 & 11.369 \\
\midrule
SketchSSM ($\tilde{G}{=}8$) & 36.1--36.7 & 8.355 & 7.042 & 12.745 & 11.735 & 9.535 & \textbf{7.870} & 12.790 & 11.698 \\
SketchSSM ($\tilde{G}{=}4$) & 35.2--36.0 & 8.424 & 7.110 & 12.828 & 11.830 & 10.538 & 9.397 & 12.988 & 12.012 \\
DSQ-H8 & 8.5--8.8 & 8.384 & 7.302 & 12.800 & 12.077 & 9.265 & 8.465 & 12.921 & 12.262 \\
PU (LRB+BDR) & 5.5--6.5 & 9.124 & 12.408 & 13.665 & 19.872 & \textbf{8.934} & 8.029 & 12.774 & 11.802 \\
\midrule
MambaMolt (r8+HRC) & 2.0--3.0 & \textbf{8.320} & \textbf{7.011} & \textbf{12.670} & \textbf{11.680} & 9.505 & 8.443 & \textbf{12.596} & \textbf{11.421} \\
MambaMolt (r4+HRC) & 1.0--1.5 & 8.346 & 7.039 & 12.691 & 11.714 & 10.074 & 8.997 & 12.806 & 11.686 \\
MambaMolt (r2+HRC) & 0.50--0.76 & 8.511 & 7.200 & 12.889 & 11.911 & 12.064 & 12.594 & 13.446 & 12.412 \\
\bottomrule
\end{tabular}
\caption{Decode-only perplexity ($\downarrow$) after 2K and 20K tokens (one-token prefill). See Appendix~\ref{app:ppl} for two additional models. r$k$+HRC denotes mean rank $k$. \textbf{Bold} marks the best non-Dense result. $^{\dagger}$Bits per state element across four models. $^{\ddagger}$Baselines adapted to Gated DeltaNet. MambaMolt uses RWT on Qwen3.5.}
\label{tab:ppl}
\end{table*}

\begin{table*}[!t]
\noindent
\begin{minipage}[t]{\columnwidth}
\centering
\footnotesize
\setlength{\tabcolsep}{3pt}
\renewcommand{\arraystretch}{1.1}
\begin{tabular}{@{}p{2.7cm}*{3}{>{\centering\arraybackslash}p{\dimexpr(\columnwidth-2.7cm-6\tabcolsep)/3\relax}}@{}}
\toprule
\textbf{RULER 64K} & \makebox[0pt][c]{Nemotron-H} & Nano & \makebox[0pt][c]{Qwen3.5$^{\ddagger}$} \\
\midrule
Dense (FP32) & 89.62 & 96.12 & 99.88 \\
\midrule
SketchSSM ($\tilde{G}{=}8$) & \textbf{90.75} & 95.88 & \textbf{100.00} \\
SketchSSM ($\tilde{G}{=}4$) & 89.12 & 96.12 & \textbf{100.00} \\
DSQ-H8 & 90.00 & 95.88 & 99.88 \\
PU (LRB+BDR) & 88.00 & 95.62 & \textbf{100.00} \\
\midrule
\multicolumn{4}{@{}l}{\textit{MambaMolt (ours)}} \\
\hspace{0.8em}r8+HRC & 90.12 & 96.00 & 99.88 \\
\hspace{0.8em}r4+HRC & 89.38 & 95.88 & \textbf{100.00} \\
\hspace{0.8em}r2+HRC & 87.88 & \textbf{96.62} & \textbf{100.00} \\
\bottomrule
\end{tabular}
\caption{RULER accuracy (\%) at 64K, averaged over four needle-in-a-haystack tasks (50 samples each). Appendix~\ref{app:ruler} reports 16K and 32K results. \textbf{Bold} marks the best non-Dense result. $^{\ddagger}$PU runs in a separate engine.}
\label{tab:ruler-long}
\end{minipage}%
\hfill
\begin{minipage}[t]{\columnwidth}
\centering
\footnotesize
\setlength{\tabcolsep}{3pt}
\renewcommand{\arraystretch}{1.1}
\begin{tabular}{@{}p{2.7cm}*{3}{>{\centering\arraybackslash}p{\dimexpr(\columnwidth-2.7cm-6\tabcolsep)/3\relax}}@{}}
\toprule
\textbf{Reasoning} & \makebox[0pt][c]{Nemotron-H} & Nano & \makebox[0pt][c]{Qwen3.5} \\
\midrule
Dense (FP32) & 55.59 & 69.67 & 73.79 \\
\midrule
SketchSSM ($\tilde{G}{=}8$) & 53.85 & 68.68 & 68.89 \\
SketchSSM ($\tilde{G}{=}4$) & 52.26 & 68.73 & 65.25 \\
DSQ-H8 & 50.93$^{\S}$ & 48.26$^{\S}$ & 32.99$^{\S}$ \\
PU (LRB+BDR) & 20.40$^{\S}$ & 27.85$^{\S}$ & 25.32$^{\S}$ \\
\midrule
\multicolumn{4}{@{}l}{\textit{MambaMolt (ours)}} \\
\hspace{0.8em}r8+HRC & \textbf{54.81} & \textbf{70.33} & \textbf{71.81} \\
\hspace{0.8em}r4+HRC & 54.35 & 69.35 & 63.11 \\
\hspace{0.8em}r2+HRC & 51.72 & 68.09 & 51.53 \\
\bottomrule
\end{tabular}
\caption{Macro-average accuracy (\%) over MATH-500, GPQA-Diamond, Minerva Math, and AIME 2025 (Tables~\ref{tab:reasoning-full}--\ref{tab:reasoning-qwen}); truncations count as errors. \textbf{Bold}: best non-Dense. $^{\S}$Sample subset (Appendix~\ref{app:protocols}).}
\label{tab:reasoning}
\end{minipage}
\end{table*}

\subsection{Numerical Stability and Storage}
\label{sec:stable}
Scalar decay attenuates accumulated state errors but cannot restore orthogonality lost through FP16 rounding. We therefore apply conditional reorthogonalization to the value-side residual \citep{daniel1976reorth} and discard negligible singular directions.

\noindent\textbf{\textit{(i$'$) Second projection.}} If $\lVert r_u\rVert^2<\frac12\lVert u_t\rVert^2$,
\begin{equation}
\begin{gathered}
p'=U^\top r_u,\\
r_u\leftarrow r_u-Up',\qquad p_u\leftarrow p_u+p'.
\end{gathered}
\label{eq:dgks}
\end{equation}
\textbf{\textit{(iv$'$) Numerical zeroing.}} With $\tau=2^{-19}$ (Appendix~\ref{app:stabilization}),
\begin{equation}
\sigma_i\leq\tau\sigma_1\Rightarrow U_{:,i},\sigma_i,V_{:,i}\leftarrow0.
\label{eq:zero}
\end{equation}
During decoding, we stochastically round only the low-rank factors $U$ and $V$ to FP16, rather than the dense state \citep{nemotronsuper2026,weng2026rounding,qin2026stall}, and retain $\Sigma$ in FP32 to preserve its dynamic range. This requires $2k(P+N+2)$ bytes per head per request, approximately 0.4--0.5\% more than all-FP16 storage. Appendix~\ref{app:method} compares alternative storage schemes.

\subsection{Head-Wise Rank Calibration (HRC)}
\label{sec:shed}
Adapting the loss-sensitive score of SketchSSM \citep[Section~4.2 and Appendix~E]{sketchssm2026}, we evaluate the output change $\Delta y_t^{(h,r)}$ from truncating head $h$ to rank $r$ using the loss gradient $g_t=\partial\mathcal{L}/\partial y_t$:
\begin{equation}
E_h(r)=\textstyle\sum_t\big(g_t^{\top}\Delta y_t^{(h,r)}\big)^2.
\label{eq:score}
\end{equation}
For each segment and layer, we normalize by $\sum_j E_j(1)$ and take the median across segments to obtain $\bar E_h(r)$.
Offline dynamic programming (Algorithm~\ref{alg:calib}) minimizes $\sum_h\bar E_h(k_h)$ over $k_h\in\{1,2,4,8,15\}$ subject to mean rank at most $\bar k$ per layer. Ranks remain fixed across requests and decoding steps, with or without RWT.

\begin{figure*}[!t]
    \centering
    \includegraphics[width=\textwidth]{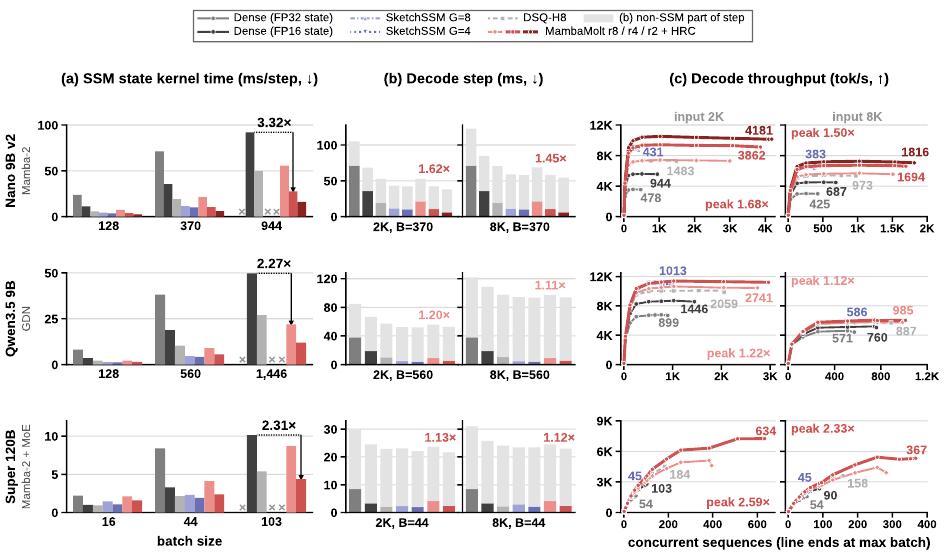}
    \caption{Decode efficiency on a single RTX PRO 6000. (a)~State-update latency without overlap at a small batch, the batch in (b), and the FP16 Dense limit ($\times$: out of memory). (b)~Decode latency near the largest common batch across both input lengths, with serial state-update time in color. (c)~Throughput versus concurrent requests. Speedups are relative to FP16-state Dense.}
    \label{fig:efficiency}
\end{figure*}

\subsection{Fused Readout-First Kernels}
\label{sec:kernels}
Low-rank storage reduces state traffic, but per-step SVD can offset the latency savings.

\paragraph{Readout first.} We compute the readout directly from the previous factors and the current write before truncation.
\begin{equation}
\hat o_t = M_t c_t = a_t\,U\big(\sigma\odot V^{\top}c_t\big) + u_t\big(b_t^{\top}c_t\big)
\label{eq:readout}
\end{equation}
where $\sigma=\operatorname{diag}(\Sigma)$ and $\odot$ denotes element-wise multiplication. Factor updates overlap with subsequent layers since only the next token requires the updated factors (Appendix~\ref{app:kernelperf}).

\par\addvspace{1.5ex}\noindent\textbf{Kernel fusion and scheduling.} KF1 (Figure~\ref{fig:overview}(b)) fuses readout and Gram--Schmidt projections in a single Triton kernel, sharing one factor read. With RWT, a separate kernel precomputes $\Gamma_h b_t$. KF1 emits the output on the main stream and buffers intermediate results, deduplicating shared keys where possible. While subsequent layers execute, KF2 (CUDA) performs Jacobi SVD and KF3 (Triton) rotates and truncates the factors on a side stream. We specialize KF3 by rank and group up to six layers per launch depending on batch size. The streams synchronize before the next token.

\paragraph{Parallel core SVD.} HRC can assign high ranks to individual heads even at a low mean rank. Processing large cores in a single thread increases register pressure. KF2 therefore uses one thread per core for $k\leq8$ and distributes larger cores across 16 lanes. Each lane holds one column, so disjoint pairs rotate concurrently via shuffles. The rank cap of 15 fits the largest core in one tile.

\section{Evaluation}
\label{sec:eval}
\subsection{Experimental Setup}
\label{sec:setup}
\paragraph{Models.} We evaluate three Mamba-2 hybrids (Nemotron-H 8B Reasoning-128K, Nemotron Nano 9B v2, and Granite-4.0-H-Tiny; \citealp{nemotronh2025,nemotronnano2_2025,granite4}) and one Gated DeltaNet hybrid (Qwen3.5 9B; \citealp{qwen35}). We use NVFP4 weights, BF16 activations, and INT4 KV caches. We evaluate H-Tiny only for perplexity and Nemotron-3-Super-120B-A12B (Super 120B; \citealp{nemotronsuper2026}) only for efficiency, transferring ranks from Nemotron-H 8B to Super.

Based on the memory--accuracy trade-offs observed at mean ranks 2, 4, and 8, we select 4 for Mamba-2 hybrids and 8 for Qwen3.5 as default HRC settings (Appendix~\ref{app:calib}; 1.3--2.0 effective bits per element). Of these, only Qwen3.5 uses RWT.

\paragraph{Baselines.} We compare against SketchSSM \citep{sketchssm2026}, DSQ-H8~\citep{qmamba2025}, and our reimplementation of Preserving Updates (PU; \citealp{preservingupdates2026}), with STEPQuant~\citep{stepquant2026} results in Appendix~\ref{app:results}. FP32-state Dense is the quality reference, and FP16-state Dense the lower-traffic serving baseline (Appendix~\ref{app:setup}).

\begin{table*}[t!]
\centering
{\footnotesize
\newcommand{\ableq}{\textcolor{gray}{$=$}}%
\newcommand{\ablp}[2]{#1\,{\fontsize{7}{8}\selectfont\color{black!70}#2}}%
\newcommand{\ablx}[2]{#1{\fontsize{7}{8}\selectfont\,\ifdim#2pt<1pt\color{red!75!black}\else\color{green!45!black}\fi$\times$#2}}%
\newcommand{\mk}[1]{\tikz[overlay,remember picture]\coordinate (#1) at (0,0);}%
\setlength{\tabcolsep}{2.4pt}%
\begin{tabular*}{\textwidth}{@{\extracolsep{\fill}}l rcc >{\hspace{4pt}}cr >{\hspace{6pt}}rcc >{\hspace{4pt}}cr@{}}
\toprule
& \multicolumn{5}{c}{\textbf{Nano 9B v2} ($r{=}4$)} & \multicolumn{5}{c}{\textbf{Qwen3.5 9B} ($r{=}8$)}\\
\cmidrule(lr){2-6}\cmidrule(l){7-11}
& \multicolumn{3}{c@{\mk{a1}}}{\textit{\color{black!65}Accuracy}} & \multicolumn{2}{@{\mk{b1}}c}{\textit{\color{black!65}Efficiency}} & \multicolumn{3}{c@{\mk{a2}}}{\textit{\color{black!65}Accuracy}} & \multicolumn{2}{@{\mk{b2}}c}{\textit{\color{black!65}Efficiency}}\\
Configuration & \multicolumn{1}{c}{PPL 20K} & \multicolumn{1}{c}{KL} & \multicolumn{1}{c}{AIME} & \multicolumn{1}{c}{MFLOP} & \multicolumn{1}{c}{ms} & \multicolumn{1}{c}{PPL 20K} & \multicolumn{1}{c}{KL} & \multicolumn{1}{c}{AIME} & \multicolumn{1}{c}{MFLOP} & \multicolumn{1}{c}{ms}\\
\midrule
Dense (FP32) & \multicolumn{1}{c}{6.971} & -- & 72.50 & 177.5 & \ablx{67.91}{0.63} & \multicolumn{1}{c}{7.987} & -- & 74.17 & 88.4 & \ablx{34.02}{0.74}\\
Dense (FP16, RN) & \ablp{6.990}{+0.02} & .0099 & 73.75 & 177.5 & \ablx{43.00}{1.00} & \ablp{7.990}{+0.00} & .0288 & 70.83 & 88.4 & \ablx{25.21}{1.00}\\
\midrule
Fixed PCA (r10/r16) & \ablp{9.617}{+2.65} & .3529 & -- & -- & \multicolumn{1}{c}{--} & \ablp{9.962}{+1.97} & .4298 & -- & -- & \multicolumn{1}{c}{--}\\
Online full SVD$^\dagger$ & \multicolumn{1}{c}{--} & -- & -- & 52{,}837 & \multicolumn{1}{c}{3$\times$10$^6$} & \multicolumn{1}{c}{--} & -- & -- & 42{,}166 & \multicolumn{1}{c}{9.6$\times$10$^5$}\\
\midrule
Online incr.\ SVD$^\dagger$ & \ablp{7.362}{+0.39} & .0709 & -- & 89.5 & \ablx{158.09}{0.27} & \ablp{8.975}{+0.99} & .2359 & -- & 91.8 & \ablx{50.34}{0.50}\\
\quad + fusion \& readout-first & \ablp{7.339}{+0.37} & .0661 & -- & 89.5 & \ablx{26.30}{1.64} & \ablp{8.974}{+0.99} & .2328 & -- & 91.8 & \ablx{20.84}{1.21}\\
\quad + kernel specialization$^\ddagger$ & \multicolumn{1}{c}{\ableq} & \ableq & \multicolumn{1}{c}{--} & 89.5 & \ablx{23.07}{1.86} & \multicolumn{1}{c}{\ableq} & \ableq & \multicolumn{1}{c}{--} & 91.8 & \ablx{19.50}{1.29}\\
\quad + stabilization & \ablp{7.336}{+0.37} & .0659 & 61.67 & 94.8 & \ablx{23.09}{1.86} & \ablp{\textbf{8.386}}{+0.40} & .2006 & 49.58 & 95.3 & \ablx{19.50}{1.29}\\
\quad + FP32 $\Sigma$, SR & \ablp{7.300}{+0.33} & .0588 & 60.83 & 94.8 & \ablx{23.17}{1.86} & \ablp{8.405}{+0.42} & .2004 & 56.67 & 95.3 & \ablx{19.66}{1.28}\\
\arrayrulecolor{gray!55}\midrule\arrayrulecolor{black}
\quad \textbf{+ HRC} & \ablp{\textbf{7.039}}{+0.07} & \textbf{.0193} & \textbf{73.75} & 238.8 & \ablx{27.05}{1.59} & \ablp{8.450}{+0.46} & .1695 & 62.08 & 144.8 & \ablx{21.42}{1.18}\\
\quad\enspace w/ parallel core SVD & \multicolumn{1}{c}{\ableq} & \ableq & \ableq & 238.8 & \ablx{25.14}{1.71} & \multicolumn{1}{c}{\ableq} & \ableq & \ableq & 144.8 & \ablx{20.17}{1.25}\\
\mk{z}\quad + RWT (Qwen3.5) & \multicolumn{1}{c}{--} & -- & -- & -- & \multicolumn{1}{c}{--} & \ablp{8.443}{+0.46} & \textbf{.1541} & \textbf{66.25} & 170.0 & \ablx{20.41}{1.24}\\
\bottomrule
\end{tabular*}%
\begin{tikzpicture}[overlay,remember picture]
\foreach \i in {1,2}{\path (a\i) -- (b\i) coordinate[pos=0.5] (m); \path (m |- z) coordinate (mz); \draw[black!28,line width=0.55pt,line cap=round,dash pattern=on 0.5pt off 1.6pt] ([yshift=2.1ex]m) -- ([yshift=-0.9ex]mz);}
\end{tikzpicture}
}
\caption{Cumulative ablation. PPL gaps and KL are relative to FP32 Dense on 20K WikiText-2 streams. AIME25: \%, 8 runs. NVFP4 step time ($B{=}256$, median of 3) and speedup over FP16 Dense. State traffic falls despite more FLOPs. \textbf{Bold}: best non-Dense. $=$: as above. $^\dagger$Estimated. $^\ddagger$Rank-specialized KF3, grouped launches, overlap.}
\label{tab:ablation}
\label{tab:latency}
\end{table*}

\subsection{Perplexity}
\label{sec:eval-ppl}
We measure perplexity on WikiText-2~\citep{merity2017pointer} and C4~\citep{raffel2020t5} over 2K and 20K teacher-forced steps after a one-token prefill.

At default ranks, 20K C4 perplexity is within 0.26 of Dense on all four hybrids (Tables~\ref{tab:ppl} and~\ref{tab:ppl-wiki-all}). WikiText-2 gaps stay below 0.25 on Mamba-2 hybrids and reach 0.46 on Qwen3.5.

More aggressive compression reveals greater sensitivity on Qwen3.5. At rank 2, its 20K WikiText-2 gap reaches 4.61, compared with 0.23 on Nano. Higher-storage baselines outperform MambaMolt in some settings, including PU and SketchSSM on Qwen3.5 WikiText-2 at 2K and 20K, respectively. This trade-off is also evident on the two pure recurrent models (Appendix~\ref{app:gen}).

\subsection{Long-Context Retrieval and Reasoning}
\label{sec:eval-long}
\paragraph{Long-context retrieval.} On four RULER~\citep{ruler2024} needle-in-a-haystack tasks (50 examples each), our default configurations remain within 1.0 percentage point of Dense at 16K--64K and within 0.25 points at 64K (Table~\ref{tab:ruler-long}, Appendix~\ref{app:ruler}).

\paragraph{Reasoning.} Averaged over MATH-500, GPQA-Diamond, Minerva Math, and AIME 2025~\citep{math2021,lightman2024verify,gpqa2023,minerva2022,balunovic2025matharena}, MambaMolt stays within 2.0 points of FP32 Dense at mean rank 8 and default ranks, above all non-Dense baselines in Table~\ref{tab:reasoning}. At mean rank 2, Nano and Nemotron-H lose 1.6 and 3.9 points on average, while Qwen3.5 loses 22.3 (10.7 at rank 4) despite perfect 64K retrieval. At default ranks, AIME 2025 accuracy drops by 5.8 and 7.9 points on Nemotron-H and Qwen3.5, respectively (Appendix~\ref{app:reasoning}).

\subsection{Decode Efficiency}
\label{sec:eval-speed}
We use one RTX PRO 6000 with NVFP4 weights and INT4 KV caches (Appendix~\ref{app:effeval}).

\paragraph{Kernel and decode latency.} At the batch sizes in Figure~\ref{fig:efficiency}(b), MambaMolt accelerates state updates by 1.40--3.41$\times$ and decoding by up to 1.62$\times$ over FP16 Dense. Nano decodes up to 1.25$\times$ faster than DSQ-H8. State updates can trail FP16 Dense at small batches.

\paragraph{Throughput and concurrency.} Under the same memory budget, MambaMolt supports up to 6.16$\times$ as many concurrent requests as FP16 Dense (Figure~\ref{fig:efficiency}(c)). On Super 120B, peak throughput improves by 2.59$\times$ at 2K and 2.33$\times$ at 8K despite matched-batch speedups of only 1.13$\times$ and 1.12$\times$. Gains diminish as KV caches grow (Section~\ref{sec:mot-memory}).

\makeatletter\edef\mmsecpen{\the\@secpenalty}\@secpenalty=0\makeatother %
\subsection{Ablation Study}
\label{sec:eval-abl}
\makeatletter\@secpenalty=\mmsecpen\relax\makeatother
\edef\mmclub{\the\clubpenalty}\clubpenalty=0 \paragraph{Accuracy.} Updating the basis online narrows the perplexity (PPL) gap to Dense relative to fixed PCA (Table~\ref{tab:ablation}). Numerical stabilization is particularly effective on Qwen3.5, while mixed-precision storage reduces KL divergence mainly on Nano. At the same mean rank, HRC reduces KL divergence by 67\% on Nano and 15\% on Qwen3.5 and improves AIME accuracy by 12.92 and 5.42 percentage points, respectively. It also narrows Nano's PPL gap from 0.33 to 0.07. On Qwen3.5, RWT further reduces KL divergence by 9\%, although the AIME difference ($+4.17$ points) is not significant ($p{=}0.13$). The PPL effects of HRC and RWT vary across evaluation sets on Qwen3.5 (Appendix~\ref{app:effres}).
\clubpenalty=\mmclub\relax

\paragraph{Latency.} At $B{=}256$ with 128-token prompts, fusion and readout-first scheduling reduce Nano's step time from an estimated 158.09 to 26.30 ms. HRC's high-rank heads add overhead; parallel core SVD offsets nearly half, reducing latency from 27.05 to 25.14 ms (1.71$\times$ over FP16 Dense).

\FloatBarrier

\section{Conclusion}

Recurrent states in hybrid language models concentrate in a few directions that evolve during decoding. MambaMolt tracks these directions via incremental SVD under a fixed memory budget. With HRC at mean rank 4 for Mamba-2 hybrids and 8 for Qwen3.5, it requires 1.3--2.0 effective bits per state element, largely preserving perplexity across four hybrids and retrieval and reasoning accuracy across three. At 2K on Super 120B (efficiency only), r4+HRC achieves 6.16$\times$ the concurrency and 2.59$\times$ the peak throughput of FP16-state Dense under the same memory budget.

\section*{Limitations}
\paragraph{Architectural scope.} MambaMolt relies on scalar decay to update low-rank factors efficiently. Extending it to channel-wise decay would require additional basis orthogonalization. HRC assigns ranks offline and cannot adapt to changes in head sensitivity across inputs or decoding steps.

\paragraph{Compression sensitivity.} The achievable compression ratio depends on the model and task. At mean rank four, retrieval accuracy degrades substantially on both pure recurrent models (Table~\ref{tab:ruler-pure}). Qwen3.5 retains perfect 64K retrieval even at mean rank two but loses 22.3 percentage points in average reasoning accuracy (Section~\ref{sec:eval-long}).

\paragraph{Numerical stability.} FP16 storage of the key-side basis can degrade weighted orthogonality, limiting the applicability of RWT. Our conservative calibration criterion disables RWT on some models despite lower output error. Even when enabled, lower KL divergence does not consistently translate into lower perplexity (Appendix~\ref{app:rwt}).

\paragraph{Serving and evaluation.} As KV caches grow with context length, recurrent states account for a smaller fraction of total memory, reducing the benefits of state compression (Section~\ref{sec:mot-memory}). State updates can be slower than FP16 Dense at small batch sizes (Section~\ref{sec:eval-speed}). We evaluate serving on a single GPU architecture and do not measure end-to-end reasoning latency, which also depends on response length. Our main accuracy results use NVFP4 weights and INT4 KV caches, and we do not isolate interactions between state compression and backbone quantization.

\bibliography{custom}

\appendix
\raggedbottom
\renewcommand{\qedsymbol}{}

\section{Recurrent State Analysis}
\label{app:state-analysis}

\subsection{Low-Rank Structure}
\label{app:lowrank}
\citet{exactinstrument2026} identifies the write map as the main reason for input-dependent changes in state mode usage in Mamba-1. We examine the relative contributions of decay and shared write directions to spectral concentration (Table~\ref{tab:rankcause}). Starting from $S_0=0$, Eq.~\eqref{eq:rec} expands to a weighted sum of rank-one writes:
\begin{equation}
S_t = \sum_{j=1}^{t} w_{t,j}\, u_j b_j^{\top}, \qquad w_{t,j} = \prod_{i=j+1}^{t} a_i ,
\label{eq:unroll}
\end{equation}

\paragraph{Singular value bounds.} We derive two upper bounds on $\sigma_{k+1}(S_t)$, the spectral-norm error of the best rank-$k$ approximation. The first considers decay alone, while the second additionally assumes that keys or values are approximately aligned with a common direction.
\begin{proposition}[Decay induced singular value bound]
\label{prop:lowrank}
For a Mamba-2 head with $S_0=0$, $0<a_t \le \bar a < 1$ and $\lVert u_t\rVert\,\lVert b_t\rVert \le \gamma$ for all $t$,
\[
\sigma_{k+1}(S_t) \le \frac{\gamma\,\bar a^{\,k}}{1-\bar a} \quad \text{for every } t .
\]
\end{proposition}
\begin{proof}
The most recent $k$ writes in Eq.~\eqref{eq:unroll} sum to a matrix of rank at most $k$. By the Eckart--Young theorem \citep{eckartyoung1936}, $\sigma_{k+1}(S_t)$ is at most the spectral norm of the older writes, which is at most $\gamma\sum_{j\ge k}\bar a^j$ by the triangle inequality.
\end{proof}
The bound can be loose when $\bar a$ approaches one. Shared key or value directions provide another explanation for spectral concentration: their aligned components sum to a matrix of rank at most one, and approximate alignment bounds the remaining singular values.
\begin{proposition}[Shared write direction]
\label{prop:key}
Under the assumptions of Proposition~\ref{prop:lowrank}, suppose there is a unit vector $\bar b$ with $\lVert b_t - (\bar b^{\top} b_t)\,\bar b\rVert \le \varepsilon \lVert b_t\rVert$ for all $t$ (or, symmetrically, a unit vector $\bar u$ with $\lVert u_t - (\bar u^{\top} u_t)\,\bar u\rVert \le \varepsilon \lVert u_t\rVert$ for all $t$). Then for every $k \ge 1$ and every $t$,
\[
\sigma_{k+1}(S_t) \le \frac{\varepsilon\,\gamma\,\bar a^{\,k-1}}{1-\bar a} .
\]
\end{proposition}
\begin{proof}
Write $b_j=(\bar b^\top b_j)\bar b+b_j^\perp$. Substituting into Eq.~\eqref{eq:unroll} gives
\[
\begin{aligned}
S_t &= \underbrace{\Big(\sum_{j=1}^{t} w_{t,j}\,(\bar b^\top b_j)\,u_j\Big)\bar b^\top}_{\text{aligned part (rank $\le 1$)}} + \underbrace{E_t}_{\text{residual part}},\\
E_t &= \sum_{j=1}^{t} w_{t,j}\,u_j(b_j^\perp)^\top .
\end{aligned}
\]
The first term has rank at most one, and each residual write satisfies $\lVert u_j(b_j^\perp)^\top\rVert_2\le\varepsilon\gamma$. Retaining the first term and the most recent $k-1$ residual writes yields a matrix of rank at most $k$. By the Eckart--Young theorem, $\sigma_{k+1}(S_t)$ is therefore bounded by the spectral norm of the remaining part of $E_t$. As in Proposition~\ref{prop:lowrank}, the triangle inequality bounds this norm by $\varepsilon\gamma\sum_{j\ge k-1}\bar a^{\,j}$. The value-aligned case follows by transposition.
\end{proof}

\begin{figure*}[p]
    \centering
    \setlength{\abovecaptionskip}{4pt}
    \includegraphics[width=\textwidth]{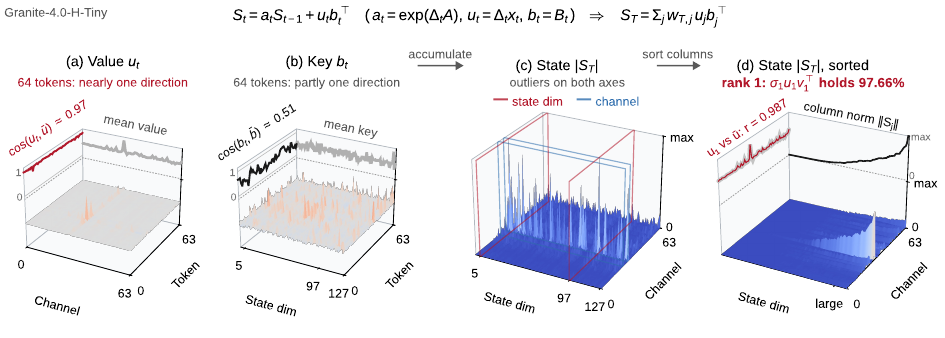}\\[1pt]
    \includegraphics[width=\textwidth]{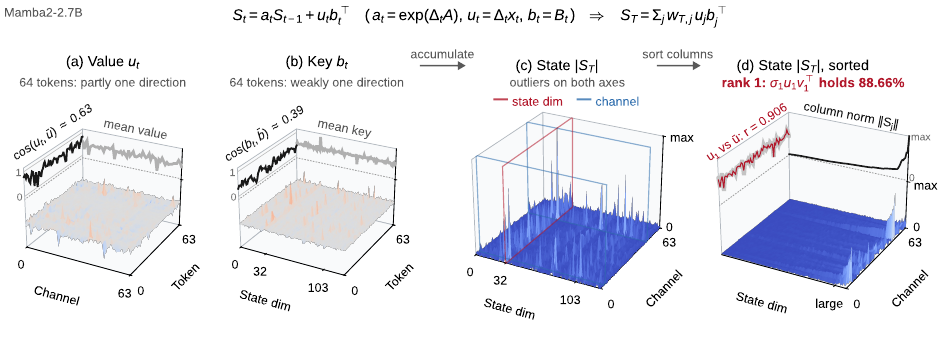}
    \caption{Shared value directions in Granite-4.0-H-Tiny (layer 34, head 1) and Mamba2-2.7B (layer 30, head 54), following Fig.~\ref{fig:statemap}. The leading singular component captures 97.66\% and 88.66\% of the state energy, respectively.}
    \label{fig:statemap-mamba}
    \vspace{\baselineskip}
    \includegraphics[width=\textwidth]{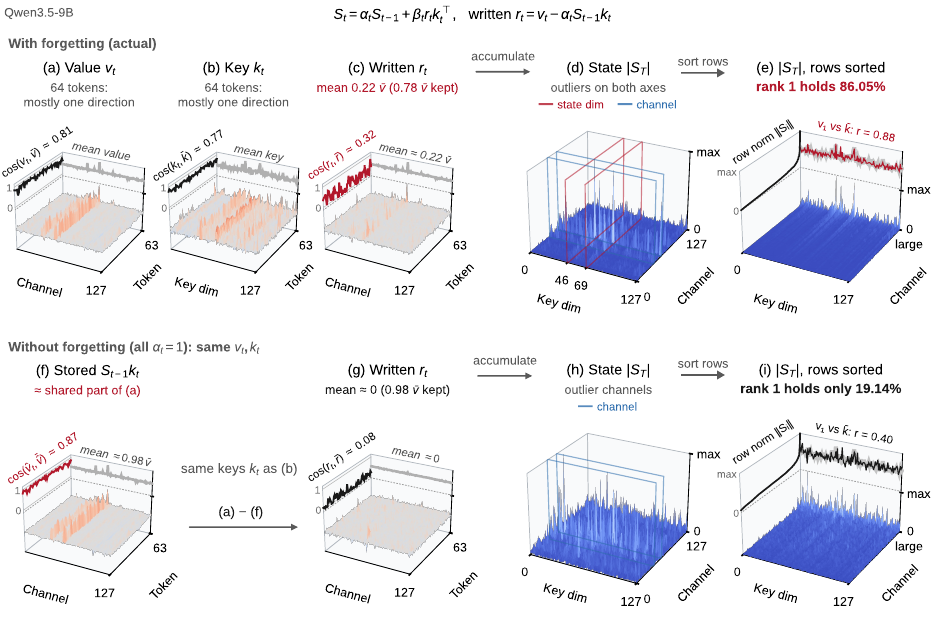}
    \caption{Effect of forgetting on a Qwen3.5 9B GDN head (layer 19, head 16). The leading singular component captures 86.05\% of the state energy with forgetting (top) and 19.14\% without it ($\alpha_t=1$, bottom).}
    \label{fig:statemap-gdn}
\end{figure*}

\paragraph{Empirical verification in Mamba-2.} To assess the roles of decay and directional alignment, we rebuild the state after removing decay or randomizing key or value directions while preserving their norms (Table~\ref{tab:rankcause}). Across all five Mamba-2 models, removing decay barely changes the median top-one energy share, whereas randomizing key or value directions clearly reduces it. The effect is stronger for keys in the three Nemotron models and for values in Granite-4.0-H-Tiny and Mamba2-2.7B (Figure~\ref{fig:statemap-mamba}).

\begin{table}[t]
\centering
\scriptsize
\setlength{\tabcolsep}{2pt}
\begin{tabular*}{\columnwidth}{@{\extracolsep{\fill}}lccccc@{}}
\toprule
Model & Key com. & Real & No decay & Rand.\ key & Rand.\ value \\
\midrule
Mamba2-2.7B$^{*}$ & 0.18 & 0.886 & 0.898 & 0.646 & 0.595 \\
Granite-4.0-H-Tiny & 0.24 & 0.977 & 0.982 & 0.853 & 0.703 \\
Nemotron-3-Nano-4B & 0.77 & 0.997 & 0.996 & 0.828 & 0.891 \\
Nemotron Nano 9B v2 & 0.84 & 0.999 & 0.998 & 0.863 & 0.921 \\
Nemotron-H 8B & 0.71 & 0.996 & 0.997 & 0.772 & 0.873 \\
\arrayrulecolor{gray!55}\midrule\arrayrulecolor{black}
Qwen3.5 4B (GDN) & 0.31 & 0.873 & 0.487 & 0.890 & 0.335 \\
Qwen3.5 9B (GDN) & 0.31 & 0.860 & 0.429 & 0.868 & 0.339 \\
\bottomrule
\end{tabular*}
\caption{State top-1 energy share (median over heads; WikiText-2, 2,048 tokens) when the state is rebuilt with one change: decay removed, or key / value directions randomized (norms kept). Real: unchanged state. Key com.: share of key energy in the token-invariant (mean) component (median over layers). $^{*}$No attention layers.}
\label{tab:rankcause}
\end{table}

\paragraph{Key commonality.} To quantify how strongly keys share a common component across tokens, we define key commonality over the $T$ tokens of a sequence as the fraction of key energy captured by the mean key:
\[
\frac{\Big\lVert \frac{1}{T}\sum_{t=1}^{T} b_t\Big\rVert^2}{\frac{1}{T}\sum_{t=1}^{T}\lVert b_t\rVert^2}.
\]
This quantity equals one when all keys are identical and nonzero. We use $b_t=B_t$ for Mamba-2 and normalized keys for GDN. Across 172 layers of the five Mamba-2 models, key commonality correlates positively with the top-one energy share (Pearson $r=0.73$ overall and 0.54--0.82 within models).

To assess how much the shared key component contributes to spectral concentration, we subtract the weighted mean
\[
\mu_b=\frac{\sum_j w_{t,j}\Delta_j b_j}{\sum_j w_{t,j}\Delta_j}
\]
from every key before rebuilding the state ($u_j=\Delta_j x_j$ in Mamba-2). Unlike key commonality, this mean uses the weights of Eq.~\eqref{eq:unroll}, so the subtraction removes a rank-one component of $S_t$. The median top-one energy share then drops to 0.56--0.74 in Mamba2-2.7B, Granite-4.0-H-Tiny, and Nemotron Nano 9B v2.

\paragraph{Sources of key commonality.} The convolution bias adds the same offset to every token before SiLU. To assess its contribution, we remove either the bias or the token mean of the bias-free convolution output. Removing the bias has a larger effect across all five Mamba-2 models, retaining 50--72\% of the original key commonality compared with 86--97\% after mean removal. Removing both reduces key commonality from 0.18--0.84 to 0.020--0.075. The input-side contribution is consistent with prior observations of anisotropy in language-model hidden representations \citep{ethayarajh2019,timkey2021}.

\paragraph{Role of forgetting in Gated DeltaNet.} Unlike Mamba-2, GDN computes each write from the difference between the current value and its prediction from the decayed state (Algorithm~\ref{alg:decode}). Without forgetting, the state can already predict the shared component of successive values, leaving little of it in the writes. Forgetting weakens this prediction and allows repeated writes along a common value direction (Figure~\ref{fig:statemap-gdn}). In Qwen3.5 9B, disabling forgetting reduces the median top-one energy share from 0.860 to 0.429 (Table~\ref{tab:rankcause}).

\subsection{State Subspace Drift During Decoding}
\label{app:drift}
All measurements in this section use Nemotron Nano 9B v2 with a BF16 backbone, without weight or KV-cache quantization.

\begin{figure}[!t]
\centering
\includegraphics[width=\columnwidth]{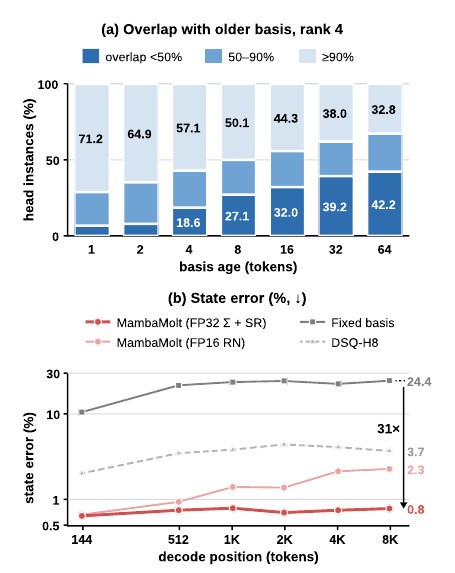}
\caption{Subspace drift in Nano 9B v2. (a) Right-subspace overlap with the rank-four basis 1--64 tokens earlier. (b) State error of MambaMolt and a fixed rank-four basis from token 128, and DSQ-H8 (8.65 bits per element).}
\label{fig:drift}
\end{figure}

\paragraph{Subspace drift.} We compute the SVD of dense recurrent states at sampled positions on eight sequences (four each from WikiText-2 and C4) with a one-token prefill, excluding head instances with state energy at most $10^{-12}$. Let $V_t\in\mathbb{R}^{N\times k}$ contain the leading $k$ right singular vectors of $S_t$. We measure subspace overlap as
\begin{equation}
O_k(s,t)=\frac{\lVert V_s^\top V_t\rVert_F^2}{k},
\label{eq:drift-overlap}
\end{equation}
where one indicates identical subspaces and zero indicates orthogonal subspaces. The fraction of head instances with rank-four overlap below 50\% grows from 7\% after one token to 42\% after 64 tokens (Figure~\ref{fig:drift}(a)). In contrast, the leading direction is largely preserved, with a median rank-one overlap above 99\% after 16 tokens. Because overlap weights all directions equally, we also measure state approximation error.

\paragraph{Fixed versus updated bases.} We compare compressed states against the FP32 reference on one 8,192-token sequence each from WikiText-2 and C4, feeding each layer dense-model inputs so that errors do not propagate across layers. At each token position $t$, we measure the energy-weighted relative state error
\begin{equation}
\mathcal{E}_t=\Big(\frac{\sum\lVert S_t-\hat S_t\rVert_F^2}{\sum\lVert S_t\rVert_F^2}\Big)^{1/2},
\label{eq:state-err}
\end{equation}
where both sums run over layers, heads, and sequences. The fixed baseline projects each reference state as $\hat S_t^{\mathrm{fixed}}=S_tV_{128}V_{128}^{\top}$, where $V_{128}$ contains the top four right singular vectors of $S_{128}$. Even with direct access to the reference state, it yields 24.4\% error at 8K, compared with 0.8\% for MambaMolt at the same uniform rank (Figure~\ref{fig:drift}(b)). DSQ-H8 reaches 3.7\% at 8.65 effective bits per element, compared with 1.31 for MambaMolt.

\subsection{Readout Importance}
\label{app:readout}

As Eq.~\eqref{eq:readout-importance} shows, a singular direction's contribution to the output depends on both its singular value and its alignment with the readout. We therefore compare ordinary and readout-weighted truncation using exact SVDs in FP64 under identical HRC allocations (mean rank 4 for Mamba-2 and 8 for GDN).

\paragraph{Empirical verification.} We use the four held-out 8,192-token Pile segments from the RWT decision (Appendix~\ref{app:models}), feeding each layer dense-model inputs. We average relative state and output errors across recurrent layers $\mathcal L$:
\begin{equation}
\begin{aligned}
E_{\mathrm{state}}
&=\frac{1}{|\mathcal L|}
\sum_{\ell\in\mathcal L}
\left(
\frac{\sum\|S_T-\hat S_T\|_F^2}
{\sum\|S_T\|_F^2}
\right)^{1/2},\\[4pt]
E_{\mathrm{out}}
&=\frac{1}{|\mathcal L|}
\sum_{\ell\in\mathcal L}
\left(
\frac{\sum\|o_t-\hat o_t\|_2^2}
{\sum\|o_t\|_2^2}
\right)^{1/2}.
\end{aligned}
\label{eq:output-error}
\end{equation}
The inner sums cover heads and segments, using the final token for state error and all tokens for output error.

Across all ten models, RWT increases state error by 4.3--40.5\% yet reduces output error by 9.5--16.5\% (Table~\ref{tab:rwt-calib}, left). Thus, better state reconstruction does not guarantee more accurate readouts. Appendix~\ref{app:rwt} examines RWT under mixed-precision storage.

\section{Method Details}
\label{app:method}

\subsection{Truncation Error Analysis}
\label{app:error}
Appendix~\ref{app:lowrank} examines why recurrent states are nearly low-rank. Here, we analyze how repeated rank truncation introduces errors during decoding, how these errors propagate across steps, and how they affect the readout. We assume fixed inputs and exact arithmetic throughout.

\paragraph{Per-step truncation error.} With orthonormal stored bases, the core $K_t$ in Eq.~\eqref{eq:core} shares the nonzero singular values of $M_t$ \citep{brand2006}. By the Eckart--Young theorem, an exact core SVD yields the optimal rank-$k$ approximation after truncation. Since a rank-one write increases the rank by at most one, the resulting Frobenius error is $\delta_t=\lVert M_t-\hat S_t\rVert_F=\tilde\sigma_{k+1}$. We bound this error in terms of the weakest stored singular component and the alignment of the new write with the retained subspaces.
\begin{lemma}[Per-step truncation bound]
\label{lem:main-drop}
\[
\delta_t \le \min\{a_t\sigma_k(\Sigma),\ \lVert r_u\rVert\,\lVert b_t\rVert,\ \lVert u_t\rVert\,\lVert r_b\rVert\} .
\]
In particular, if either $r_u=0$ or $r_b=0$, the new write incurs no truncation error, regardless of its magnitude.
\end{lemma}
\begin{proof}
We construct three approximations to $M_t$, each of rank at most $k$. Dropping the smallest singular component of the decayed state and retaining the entire new write gives Frobenius error $a_t\sigma_k(\Sigma)$. Alternatively, projecting $u_t$ onto the column span of $U$ leaves a residual $r_u b_t^\top$ with Frobenius norm $\lVert r_u\rVert\lVert b_t\rVert$. Similarly, projecting $b_t$ onto the column span of $V$ gives the third bound. By optimality, the truncation error cannot exceed the minimum of these three errors.
\end{proof}

\paragraph{Accumulated truncation error.} Lemma~\ref{lem:main-drop} bounds the error at a single step; we now examine how successive truncation errors accumulate.
\begin{theorem}[Bounded error]
\label{thm:main-bound}
Suppose the dense state $S_t$ and the compressed state $\hat S_t$ share the same nonnegative decay factors and receive identical, state-independent writes, starting from $S_0$ and its best rank-$k$ approximation $\hat S_0$. Let $\varepsilon_t=\lVert S_t-\hat S_t\rVert_F$ and $\delta_0=\varepsilon_0$. Then
\[
\varepsilon_t\le a_t\varepsilon_{t-1}+\delta_t .
\]
If $a_t\le\bar a<1$ and $\delta_t\le\bar\delta$ uniformly, including the initial error $\delta_0$, then
\[
\varepsilon_t\le\frac{\bar\delta}{1-\bar a},
\]
independently of the decoding length.
\end{theorem}
\begin{proof}
Identical writes give $S_t-M_t=a_t(S_{t-1}-\hat S_{t-1})$. Applying the triangle inequality yields the recurrence. Unrolling it gives $\varepsilon_t\le\sum_{j=0}^{t}\bar a^{\,t-j}\delta_j$, which is bounded by $\bar\delta/(1-\bar a)$ using the geometric series.
\end{proof}
Together with Lemma~\ref{lem:main-drop}, this recurrence shows how alignment with the retained subspaces limits newly introduced errors, while subsequent decay attenuates errors from earlier steps.

\paragraph{Extension to Gated DeltaNet.} For fixed inputs, the state-dependent GDN update right multiplies the previous state by $\alpha_t(I-\beta_t k_t k_t^\top)$ before adding the write, giving
\[
S_t-M_t=\alpha_t(S_{t-1}-\hat S_{t-1})(I-\beta_t k_t k_t^\top).
\]
With unit-norm keys and $\beta_t\in[0,1]$, the spectral norm of $I-\beta_t k_t k_t^\top$ is at most one. The same error recurrence therefore holds with $a_t=\alpha_t$, and the accumulated error bound follows under the corresponding decay and truncation assumptions.

\paragraph{Readout error.} Readout-first computes the output from $M_t$ before truncation, so the readout error depends only on the propagated state error:
\begin{equation}
\lVert \hat o_t-o_t\rVert=\lVert (M_t-S_t)\,c_t\rVert\le a_t\,\varepsilon_{t-1}\lVert c_t\rVert .
\label{eq:readout-err}
\end{equation}
Thus, even a singular component discarded at the current step contributes fully to the current readout.

\begin{remark}[Rank truncation vs. quantization]
\label{rem:bits}
State quantization can discard updates smaller than half a quantization interval through rounding, and such losses can accumulate along the same direction when decay is weak \citep{preservingupdates2026}. In contrast, Lemma~\ref{lem:main-drop} guarantees zero truncation error whenever either write vector lies within its corresponding retained subspace, regardless of magnitude. Both methods can exhibit contractive error propagation under scalar decay, but differ in how compression errors arise.
\end{remark}

\paragraph{Scope.} The accumulated error bound can be loose when $\bar a$ approaches one. Our analysis excludes errors from finite Jacobi sweeps, FP16 rounding, numerical zeroing, and propagation through other layers or generated tokens. Extending the update to channel-wise decay generally requires an additional basis correction, such as QR factorization, since channel-wise scaling can disrupt orthogonality. We do not evaluate this extension.

\begin{table*}[t]
\centering
\newcommand{\rup}[1]{\,\makebox[2.45em][l]{{\fontsize{6}{7}\selectfont\color{red!75!black}$+$#1\%}}}
\newcommand{\rdn}[1]{\,\makebox[2.45em][l]{{\fontsize{6}{7}\selectfont\color{green!45!black}$-$#1\%}}}
\fontsize{8}{9.6}\selectfont
\setlength{\tabcolsep}{2.5pt}
\begin{tabular}{lc rr rr rr cc rr}
\toprule
 & & \multicolumn{4}{c}{Exact truncation (FP64)} & \multicolumn{3}{c}{Our storage (FP16 $U,V$ + SR, FP32 $\Sigma$)} & & \multicolumn{2}{c}{KL divergence} \\
\cmidrule(lr){3-6}\cmidrule(lr){7-9}\cmidrule(lr){11-12}
 & & \multicolumn{2}{c}{State error (\%)} & \multicolumn{2}{c}{Output error (\%)} & \multicolumn{2}{c}{Output error (\%)} & $\Delta$Unstable-head & & \multicolumn{2}{c}{(WikiText-2)} \\
\cmidrule(lr){3-4}\cmidrule(lr){5-6}\cmidrule(lr){7-8}
Model & $k$ & off & \multicolumn{1}{c}{on} & off & \multicolumn{1}{c}{on} & off & \multicolumn{1}{c}{on} & rate (pp) & RWT & off & \multicolumn{1}{c}{on} \\
\midrule
\multicolumn{12}{l}{\textbf{\textit{Mamba-2 hybrid}}} \\
Nano 9B v2 & 4 & 4.10 & 5.51\rup{34.3} & 2.81 & 2.38\rdn{15.3} & 3.44 & \underline{49.82}\rup{1348} & \underline{+1.77--1.97} & off & .0169 & .0187\rup{10} \\
Nemotron-H 8B & 4 & 4.54 & 6.05\rup{33.3} & 2.68 & 2.28\rdn{14.9} & 3.44 & 2.82\rdn{18.0} & \underline{+1.60--1.74} & off & .0455 & .0411\rdn{10} \\
Granite-4.0-H-Tiny & 4 & 3.66 & 4.20\rup{14.8} & 1.18 & 1.03\rdn{12.9} & 1.79 & 1.22\rdn{31.8} & \underline{+3.59--3.79} & off & .0768 & .0731\rdn{5} \\
Nemotron-3-Nano-4B & 4 & 2.25 & 3.17\rup{40.5} & 2.02 & 1.71\rdn{15.5} & 3.07 & \underline{5.05}\rup{64.5} & \underline{+3.32--3.47} & off & .0286 & .0460\rup{61} \\
Granite-4.0-H-1B & 4 & 7.16 & 8.51\rup{18.8} & 3.25 & 2.75\rdn{15.6} & 3.35 & 2.84\rdn{15.2} & \underline{+1.26--1.30} & off & .0490 & .0439\rdn{11} \\
\multicolumn{12}{l}{\textbf{\textit{Pure Mamba-2}}} \\
\rowcolor{gray!13}Mamba2-2.7B$^\dagger$ & 4 & 5.03 & 5.73\rup{13.9} & 2.61 & 2.36\rdn{9.5} & 2.66 & 2.40\rdn{9.8} & +0.35--0.39 & on & .0508 & .0486\rdn{4} \\
\multicolumn{12}{l}{\textbf{\textit{Gated DeltaNet hybrid}}} \\
\rowcolor{gray!13}Qwen3.5 9B & 8 & 21.73 & 23.10\rup{6.3} & 5.67 & 4.93\rdn{13.0} & 5.71 & 4.98\rdn{12.8} & +0.20--0.39 & on & .1539 & .1432\rdn{7} \\
\rowcolor{gray!13}Qwen3.5 4B & 8 & 19.27 & 20.48\rup{6.3} & 4.81 & 4.17\rdn{13.3} & 4.84 & 4.20\rdn{13.2} & +0.26--0.42 & on & .1235 & .1112\rdn{10} \\
\rowcolor{gray!13}Olmicro 2.7B & 8 & 17.78 & 19.00\rup{6.9} & 3.43 & 2.96\rdn{13.8} & 3.46 & 3.00\rdn{13.3} & +0.33--0.39 & on & .0499 & .0343\rdn{31} \\
\multicolumn{12}{l}{\textbf{\textit{Pure Gated DeltaNet}}} \\
\rowcolor{gray!13}GDN-1.3B & 8 & 46.55 & 48.54\rup{4.3} & 27.28 & 22.77\rdn{16.5} & 27.29 & 22.87\rdn{16.2} & +0.00--0.26 & on & .1933 & .1623\rdn{16} \\
\bottomrule
\end{tabular}
\caption{Effect of RWT on ten models with HRC. Left: state and output errors (\%) under exact FP64 truncation. Middle: mean output errors and changes in unstable-head rates (percentage points, range over three SR seeds) under mixed-precision storage. RWT is enabled (shaded) only if every seed reduces output error and increases the unstable-head rate by at most one percentage point; underlined values fail these criteria. Right: KL divergence from FP32 Dense on WikiText-2 at 8K tokens ($^\dagger$2K), averaged over three SR seeds and not used in the decision; the other columns use held-out Pile segments. Small colored numbers give the relative change from RWT off, computed from unrounded values (red: increase, green: decrease).}
\label{tab:rwt-calib}
\end{table*}

\subsection{Readout-Weighted Truncation}
\label{app:rwt}
\paragraph{Readout-weighted objective.} Appendix~\ref{app:readout} shows that a more accurate state reconstruction does not necessarily yield a more accurate readout. We therefore assess a truncation error $E_t=M_t-X$ by its effect on future outputs. Since readout precedes truncation, the current output is unaffected.

For a future token $s>t$, the truncation error propagates through the intervening recurrent updates. Holding subsequent inputs fixed and excluding later truncation errors, we obtain $\Delta o_s=E_td_{t,s}$, where
\begin{equation}
\begin{aligned}
d_{t,s}&=A_{t+1}\cdots A_sc_s,\\
A_j&=
\begin{cases}
a_jI & \text{Mamba-2},\\
a_j(I-\beta_jk_jk_j^\top) & \text{GDN}.
\end{cases}
\end{aligned}
\end{equation}
Here, $c_s=q_s$ for GDN. The vector $d_{t,s}$ describes how token $s$ reads the state at time $t$. We aggregate these directions into a single matrix $G_t$, weighting each squared output error by the inverse reference output energy, $w_s=1/(N\|o_s\|_2^2)$:
\begin{equation}
\begin{gathered}
G_t=\sum_{s>t}w_sd_{t,s}d_{t,s}^\top,\\
\begin{aligned}
\sum_{s>t}w_s\|\Delta o_s\|_2^2
&=\operatorname{tr}(E_tG_tE_t^\top)\\
&=\|E_tG_t^{1/2}\|_F^2.
\end{aligned}
\end{gathered}
\label{eq:rwt-g}
\end{equation}
Thus, minimizing future output error amounts to minimizing a weighted state reconstruction error.

\paragraph{Estimating readout importance.} Computing $G_t$ requires future tokens, which are unavailable during decoding. We instead estimate a fixed metric for each head from calibration data.

Starting from $G_T=0$, we compute $G_{t-1}=A_t(w_tc_tc_t^\top+G_t)A_t^\top$ in a backward pass. We average $G_t$ over positions and eight 1,024-token Pile segments (Appendix~\ref{app:models}) to obtain $\bar G_h$, then normalize and regularize it as $\Gamma_h=\bar G_h/(\operatorname{tr}(\bar G_h)/N)+10^{-3}I$. Replacing $G_t$ in Eq.~\eqref{eq:rwt-g} with $\Gamma_h$ yields Eq.~\eqref{eq:rwt-obj}. All requests share the resulting metric. Re-estimating $\Gamma_h$ from either half of these segments increases KL divergence by 1.3\% and 3.6\% on Qwen3.5 9B (r8+HRC+RWT), relative to 0.01286 with all eight (exact truncation, NVFP4, eight 8,192-token AIME 2025 traces).

\paragraph{Weighted incremental update.} With $L=\Gamma_h^{1/2}$, Eq.~\eqref{eq:rwt-obj} reduces to ordinary low-rank approximation of $M_tL$. At handoff, we factor $S_0L\approx U\Sigma W^\top$ and store $V=L^{-1}W$, yielding $V^\top\Gamma_hV=I$ on active columns under an exact SVD in exact arithmetic.

Projecting $Lb_t$ onto $LV$ gives $p_b=V^\top\Gamma_hb_t$ (Eq.~\eqref{eq:rwt-proj}). Since $V^\top\Gamma_hr_b=0$, the residual satisfies $r_b^\top\Gamma_hr_b=r_b^\top\Gamma_hb_t$ (Eq.~\eqref{eq:rwt-norm}). Both operations therefore reuse $\Gamma_hb_t$. Mapping the rotated basis back through $L^{-1}$ leaves Eq.~\eqref{eq:rotate} unchanged.

\paragraph{Numerical stability.} Although RWT reduces output error on all ten models in FP64 (Table~\ref{tab:rwt-calib}), FP16 storage of $V$ can degrade weighted orthogonality and invalidate Eq.~\eqref{eq:rwt-norm}. The fused kernel clamps the squared residual norm estimate to $[\lambda_{\min}(\Gamma_h)\|r_b\|^2,\lambda_{\max}(\Gamma_h)\|r_b\|^2]$ without restoring orthogonality.

On Nano, storing $V$ in FP32 restores stability but increases state memory by 61\%. With this storage, RWT reduces KL divergence by 6.0\% (three SR seeds, Table~\ref{tab:rwt-calib} setup). Reorthogonalizing $V$ every 64 tokens also restores stability but increases state-update time by 30--41\% over no RWT.

\paragraph{Residual suppression.} Even after clamping, small residuals can be dominated by FP16 rounding errors. To avoid introducing spurious basis directions, we set $q_b$ and $\rho_b$ to zero when $\|r_b\|_2^2\le 2^{-16}\sum_j p_{b,j}^2\|v_j\|_2^2$ or $\rho_b^2\le10^{-30}$, where $v_j$ denotes the $j$-th column of $V$ and $\rho_b^2$ is evaluated after clamping.

\paragraph{Model-level calibration.} We evaluate RWT on four held-out 8,192-token Pile segments (Appendix~\ref{app:models}) with three SR seeds under mixed-precision storage. We replay cached dense-model inputs to isolate recurrent errors and use identical HRC allocations with and without RWT. The decision at mean rank four for Mamba-2 or eight for GDN applies to all rank budgets.

At the final token, we classify a head as unstable if either $\|U^\top U-I\|_F$ or $\|V^\top\Gamma_hV-I\|_F$ exceeds 0.5, or if any factor contains non-finite values. We consider only active columns ($\sigma_i>0$), use $\Gamma_h=I$ when RWT is disabled, and compute the unstable-head rate over all head--segment pairs.

We enable RWT only if every seed lowers output error (Eq.~\eqref{eq:output-error}) and increases the unstable-head rate by at most one percentage point. All five Mamba-2 hybrids exceed this limit (+1.3--3.8 points), so we disable RWT even on Nemotron-H, H-Tiny, and Granite-4.0-H-1B, where output error decreases.

\paragraph{Threshold sensitivity.} Varying the allowed increase in the unstable-head rate from 0.5 to 1.25 percentage points leaves all ten decisions unchanged. The orthogonality cutoff has a larger effect. With the one-point limit fixed, cutoffs of 0.1 and 0.25 change four decisions and one decision, respectively. Throughout 0.1--0.5, every disabled model exhibits a larger rate increase than any enabled model. At 1.0, this separation disappears, and Nemotron-H and Granite-4.0-H-1B qualify.

\paragraph{KL divergence.} Although excluded from calibration decisions, KL divergence changes in the same direction as mixed-precision output error across all ten models (Table~\ref{tab:rwt-calib}). RWT reduces KL divergence by 4--31\% on all five enabled models. Among disabled models, it increases KL divergence by 10\% on Nano and 61\% on Nemotron-3-Nano-4B but reduces it by 5--11\% on the remaining three, reflecting our conservative stability criterion.

\paragraph{Perplexity.} Improved output fidelity does not consistently translate into lower perplexity. On the same 8K WikiText-2 segments, RWT reduces perplexity by 4.7\% on GDN-1.3B but increases it by 1.2\% and 2.7\% on Qwen3.5 9B and 4B, respectively. Even under exact truncation, RWT increases 2K WikiText-2 perplexity by 9.4\% on Qwen3.5 9B at mean rank four. Appendix~\ref{app:effres} further examines how these effects vary across evaluation sets.

\subsection{Numerical Stability and Storage}
\label{app:stabilization}
Section~\ref{sec:stable} introduces conditional reorthogonalization \citep{daniel1976reorth,giraud2005cgs} and numerical zeroing for FP16 factor updates. We examine the zeroing error and threshold sensitivity. For value-side and unweighted key-side residuals, we omit directions with norms at most $10^{-30}$. Numerical zeroing uses the singular values returned by KF2 before column renormalization.

\paragraph{Zeroing error.} Numerical zeroing removes directions with small singular values. Let $\mathcal Z_t=\{i:\sigma_i\le\tau\sigma_1\}$ denote the zeroed directions. Since $\tau<1$, the leading direction is never zeroed when $\sigma_1>0$, so $|\mathcal Z_t|\le k-1$. For orthonormal factors, the resulting Frobenius error is
\[
\lVert\Delta S_{\mathrm{zero}}\rVert_F=\Big(\sum_{i\in\mathcal Z_t}\sigma_i^2\Big)^{1/2}\le\sqrt{k-1}\,\tau\sigma_1.
\]
This error can be incorporated into the per-step truncation error $\delta_t$ of Appendix~\ref{app:error}. With RWT, the same bound holds for $\|\Delta S_{\mathrm{zero}}\Gamma_h^{1/2}\|_F$ when $U^\top U=I$ and $V^\top\Gamma_hV=I$ on active columns. Neither bound establishes stability under FP16 arithmetic.

\paragraph{Threshold selection.} We vary $\tau$ at mean rank four with HRC, disabling RWT and the second Gram--Schmidt pass and using one SR seed. We evaluate Qwen3.5 on WikiText-2 (eight 8K sequences) and Nemotron-H and Nano on the Pile (tokens 1K--2K of 16 sequences). Relative to no zeroing, $\tau=2^{-19}$ lowers perplexity from 10.470 to 9.462 on Qwen3.5 and from 7.018 to 6.524 on Nemotron-H, with little change on Nano. A threshold of $2^{-10}$ further improves Qwen3.5 but slightly degrades both hybrids. Perplexity varies little across $2^{-16}$--$2^{-20}$, motivating a common threshold of $2^{-19}$. Table~\ref{tab:ablation} evaluates both rules jointly.

\paragraph{Mixed-precision factor storage.} During decoding, we store $U$ and $V$ in FP16 with stochastic rounding (SR) and retain $\Sigma$ in FP32. This requires $2k(P{+}N{+}2)$ bytes per head per request, corresponding to $16k(P{+}N{+}2)/(PN)$ effective bits per state element. On Nano 9B v2 at uniform rank four (Table~\ref{tab:storage}), either SR or FP32 singular values alone increase state error, whereas combining them reduces it from 2.31\% to 0.76\%, approaching the 0.63\% of exact truncation.

\begin{table}[t]
\centering
\scriptsize
\setlength{\tabcolsep}{3pt}
\begin{tabular*}{\columnwidth}{@{\extracolsep{\fill}}llccc@{}}
\toprule
$U,V$ & $\Sigma$ & State err.\ (\%) & Output err.\ (\%) & Unstable (\%) \\
\midrule
FP16 RN & FP16 & 2.31 & 3.74 & 0.75 \\
FP16 SR & FP16 & 2.92 & 3.44 & 0.64--0.74 \\
FP16 RN & FP32 & 5.60 & 7.06 & 0.80 \\
FP16 SR$^{\star}$ & FP32 & 0.76 & 1.58 & 0.59--0.67 \\
FP32 & FP32 & 0.62 & 1.16 & 0.20 \\
\midrule
\multicolumn{2}{@{}l}{Exact truncation (FP64)} & 0.63 & 1.16 & -- \\
\bottomrule
\end{tabular*}
\caption{Factor storage ablation on Nano 9B v2 at uniform rank four (Fig.~\ref{fig:drift}(b)). Errors are pooled over layers (Eq.~\eqref{eq:state-err}), unlike Table~\ref{tab:rwt-calib}, using the final state and all outputs. RN: round-to-nearest. SR: stochastic rounding (mean or range over three seeds). $^{\star}$Default.}
\label{tab:storage}
\end{table}

\subsection{Head-Wise Rank Calibration}
\label{app:calib}

\begin{figure*}[!t]
    \centering
    \includegraphics[width=\textwidth]{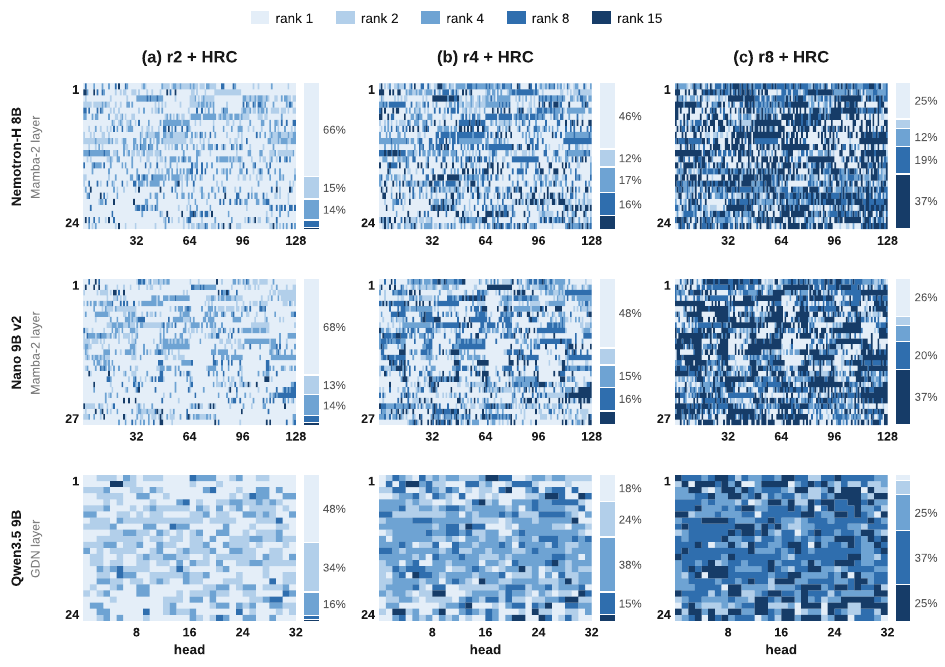}
    \caption{Per-head ranks chosen by HRC at mean rank 2 (a), 4 (b), and 8 (c), with candidate ranks $\{1,2,4,8,15\}$. Each row is a layer and each column a head; the bar on the right of each panel gives the share of heads at each rank.}
    \label{fig:alloc}
\end{figure*}

\paragraph{Allocation criterion.} SketchSSM optimizes sketch ranks under a global read-traffic budget, whereas HRC allocates persistent state memory independently within each layer. On Nano at mean rank four, loss-based allocation reduces the perplexity gap to Dense by 36\% at 2K and 37\% at 8K relative to absolute-energy allocation on WikiText-2. When increasing the rank from 1 to 15, the top 20\% of heads ranked by loss-proxy reduction account for 90.3\% of the total reduction, compared with 55.7\% when ranked by absolute discarded energy (computed from dense decode states on a separate Pile sample). As measured by the loss proxy, discarded energy alone does not fully capture head sensitivity to rank truncation. At mean rank four, nearly half of the heads in Nano and Nemotron-H receive rank one, whereas Qwen3.5 favors intermediate ranks (Figure~\ref{fig:alloc}).

\algrenewcommand\algorithmicrequire{\textbf{Require:}}
\algrenewcommand\algorithmicensure{\textbf{Output:}}
\providecommand{\shed}{HRC}
\setcounter{dbltopnumber}{2}\renewcommand{\dbltopfraction}{0.95}

\paragraph{Stability of rank allocation.} Segment-wise normalization and median aggregation limit the influence of outliers (Algorithm~\ref{alg:calib}). Doubling the calibration set (Appendix~\ref{app:models}) preserves about 97\% of head assignments on Nano and Nemotron-H and over 91\% on Qwen3.5 9B.

\paragraph{Rank cap.} Rank 15 is the largest rank whose $(k{+}1)\times(k{+}1)$ core fits KF2's 16-lane Jacobi tile for ranks 9--15. On Nano at batch size 256 and mean rank four, raising the cap from 8 to 15 increases decoding latency by 4.6\% but narrows the 2K perplexity gap from 0.117 to 0.067. Latency varies by less than 0.8\% across caps 11--15.

\begin{algorithm*}[p]
\caption{\shed{} and RWT calibration (offline).}
\label{alg:calib}
\small\linespread{1.2}\selectfont
\begin{algorithmic}[1]
\Require Calibration segments $\mathcal{D}$ and $\mathcal{D}_\Gamma$, held-out segments $\mathcal{D}_{\mathrm{eval}}$, mean rank budget $\bar k$, candidate ranks $\mathcal{R}{=}\{1,2,4,8,15\}$
\Ensure Rank $k_{l,h}$ of every head, with $\sum_h k_{l,h} \le \bar k H$ in every layer $l$, and metric $\Gamma_h$\vspace{5pt}
\Statex \textbf{Offline score estimation (once per model)}
\For{each segment $d \in \mathcal{D}$, layer $l$, head $h$, rank $r \in \mathcal{R}$}
  \State $E^{d}_{l,h}(r) \gets \sum_t \big(g_t^{\top} \Delta y_t^{(h,r)}\big)^2$ \Comment{$g_t = \partial \mathcal{L}/\partial y_t$; FP16, no stabilization, $\Gamma_h{=}I$ (Equation~\ref{eq:score})}
\EndFor
\State $\bar E_{l,h}(r) \gets \operatorname{median}_{d \in \mathcal{D}} \Big[ E^{d}_{l,h}(r) \,\big/ \textstyle\sum_{h'} E^{d}_{l,h'}(1) \Big]$ for all $l$, $h$, and $r \in \mathcal{R}$ \Comment{per-segment normalization and median}\vspace{5pt}
\Statex \textbf{Rank allocation (for each budget $\bar k$)}
\For{each layer $l$}
  \State $k_{l,\cdot} \gets \arg\min \sum_h \bar E_{l,h}(k_{l,h})$ \ s.t.\ $k_{l,h} \in \mathcal{R}$, \ $\sum_h k_{l,h} \le \bar k H$ \Comment{multiple-choice knapsack (DP)}
\EndFor
\Statex \textbf{Readout-weighted truncation (once per model)}
\State $\Gamma_h \gets \bar G_h/(\operatorname{tr}(\bar G_h)/N)+10^{-3}I$, with $\bar G_h$ the mean of $G_t$ over $\mathcal{D}_\Gamma$ \Comment{for each head $h$ (Appendix~\ref{app:rwt})}
\State Compare RWT on and off on $\mathcal{D}_{\mathrm{eval}}$ at $\bar k{=}4$ (Mamba-2) or $8$ (GDN) with three SR seeds
\State $\Gamma_h \gets I$ for all heads if the criteria of Table~\ref{tab:rwt-calib} are not met
\State \Return $k$, $\Gamma$
\end{algorithmic}
\end{algorithm*}

\begin{algorithm*}[p]
\caption{MambaMolt inference for one head (rank $k{=}k_{l,h}$ from Algorithm~\ref{alg:calib}).}
\label{alg:decode}
\small\linespread{1.2}\selectfont
\begin{algorithmic}[1]
\Require Rank $k$, metric $\Gamma_h$ ($I$ if RWT is disabled), Jacobi sweeps $s{=}6$, zeroing threshold $\tau{=}2^{-19}$
\Ensure Readout $o_t$ at each step and updated factors $U,\sigma,V$\vspace{5pt}
\Statex \hspace{\algorithmicindent}\textit{Mamba-2:} $a_t{=}\exp(\Delta_t A)$, \ $u_t{=}\Delta_t x_t$, \ $b_t{=}B_t$, \ $c_t{=}C_t$; \ the skip term $D x_t$ is added to $o_t$
\Statex \hspace{\algorithmicindent}\textit{Gated DeltaNet:} $a_t{=}\alpha_t$, \ $u_t{=}\beta_t\big(v_t - \alpha_t \hat S_{t-1} k_t\big)$ with $\hat S_{t-1} k_t = U(\sigma \odot V^{\top} k_t)$, \ $b_t{=}k_t$, \ $c_t{=}q_t$\vspace{5pt}
\State Initialize the full state $S_0$ from prefill
\State $(U,\sigma,W) \gets$ top-$k$ SVD of $S_0\Gamma_h^{1/2}$, \ $V \gets \Gamma_h^{-1/2}W$; write $U, V$ (FP16, RN) and $\sigma$ (FP32) to HBM
\While{decoding continues}\vspace{5pt}
  \Statex \hspace{\algorithmicindent}\textbf{KF1. Readout and core construction (main stream)}
  \State Read $U, \sigma, V$ from HBM; form $a_t, u_t, b_t, c_t$ \Comment{$2k(P{+}N{+}2)$ bytes vs.\ $4PN$ (FP32 Dense)}
  \State $o_t \gets a_t\, U\big(\sigma \odot V^{\top} c_t\big) + u_t \big(b_t^{\top} c_t\big)$; emit $o_t$ \Comment{Equation~\ref{eq:readout}}
  \State $p_u \gets U^{\top} u_t$, \ $r_u \gets u_t - U p_u$ \Comment{Gram--Schmidt}
  \State $z \gets \Gamma_h b_t$, \ $p_b \gets V^{\top} z$, \ $r_b \gets b_t - V p_b$ \Comment{Equation~\ref{eq:rwt-proj}}
  \State $\rho_b^2 \gets \operatorname{clip}(r_b^{\top} z)$ if RWT is enabled, otherwise $\rho_b \gets \lVert r_b \rVert$ \Comment{Equation~\ref{eq:rwt-norm}, Appendix~\ref{app:rwt}}
  \State $\rho_b \gets 0$ if RWT is enabled and the suppression criterion holds \Comment{Appendix~\ref{app:rwt}}
  \If{$\lVert r_u \rVert^2 < \lVert u_t \rVert^2 / 2$}
    \State $\delta \gets U^{\top} r_u$, \ $p_u \gets p_u + \delta$, \ $r_u \gets r_u - U\delta$ \Comment{DGKS (value side)}
  \EndIf
  \State $K_t \gets \begin{bmatrix} a_t \operatorname{diag}(\sigma) & 0 \\ 0 & 0 \end{bmatrix} + \begin{bmatrix} p_u \\ \lVert r_u \rVert \end{bmatrix} \begin{bmatrix} p_b \\ \rho_b \end{bmatrix}^{\!\top}$ \Comment{$(k{+}1)\times(k{+}1)$ core}
  \State Pass $K_t$, $r_u$, $r_b$, $\rho_b$ to the buffer\vspace{5pt}
  \Statex \hspace{\algorithmicindent}\textbf{KF2. Parallel core SVD (side stream)}
    \State $(\tilde U, \tilde \sigma, \tilde V) \gets \textsc{Jacobi}(K_t, s)$ \Comment{$k{+}1$ triplets, unsorted}\vspace{5pt}
  \Statex \hspace{\algorithmicindent}\textbf{KF3. Rotation and truncation (side stream)}
  \State $q_u \gets r_u / \lVert r_u \rVert$, \ $q_b \gets r_b / \rho_b$ (set to $0$ if negligible)
  \State $\mathcal I \gets \{1,\dots,k{+}1\}\setminus\{\arg\min_i \tilde\sigma_i\}$ \Comment{drop the smallest triplet}
  \State $U \gets [\,U \; q_u\,]\, \tilde U_{:,\mathcal I}$, \ $V \gets [\,V \; q_b\,]\, \tilde V_{:,\mathcal I}$, \ $\sigma \gets \tilde \sigma_{\mathcal I}$
  \State Normalize the nonzero columns of $U$ (and of $V$ if RWT is disabled), multiplying their norms into $\sigma$
  \State Zero $U_{:,i}$, $\sigma_i$, $V_{:,i}$ for every $i \in \{1,\dots,k\}$ with $(\tilde\sigma_{\mathcal I})_i \le \tau \max_j \tilde\sigma_j$ \Comment{numerical zeroing}
  \State Write $U, V$ (FP16, SR) and $\sigma$ (FP32) to HBM
\EndWhile
\end{algorithmic}
\end{algorithm*}

\subsection{Detailed Algorithms}
\label{app:alg}

Algorithm~\ref{alg:calib} summarizes offline HRC and RWT calibration, reusing loss scores across rank budgets. Algorithm~\ref{alg:decode} details prefill initialization and decoding with the resulting per-head ranks. KF2 and KF3 overlap with subsequent layers and complete before the next decoding step (Section~\ref{sec:kernels}).

\section{Experimental Setup}
\label{app:setup}

\subsection{Models}
\label{app:models}
Table~\ref{tab:models} summarizes the model architectures and recurrent state dimensions. Appendix~\ref{app:gen} additionally evaluates Nemotron-3-Nano-4B~\citep{nemotron3nano4bcard2026}, Qwen3.5 4B~\citep{qwen35}, Mamba2-2.7B~\citep{mamba2_2024}, and GDN-1.3B~\citep{gdn2025,wang2025hybrid}. Granite-4.0-H-1B~\citep{granite4h1b} and Olmicro 2.7B Base~\citep{olmicro2026} are used only for RWT evaluation (Table~\ref{tab:rwt-calib}).

We emulate NVFP4 weights in BF16 for quality evaluation and use packed NVFP4 checkpoints for serving. Weight quantization excludes embeddings, the language-model head, short convolutions, and MoE routers. We quantize KV caches per token and head after a Hadamard rotation.

\paragraph{Offline calibration.} We calibrate HRC and estimate $\Gamma_h$ using $400\times512$ and $8\times1{,}024$ tokens, respectively, from a pool of 1,000 Pile validation documents~\citep{gao2020pile}. HRC scores use every eighth token after the first 128 tokens of each segment. RWT activation uses four held-out 8,192-token segments from the disjoint documents 1,000--1,999. Both RWT stages sample evenly spaced segments from concatenated documents. Calibration and evaluation data are disjoint. On a single RTX PRO 6000, HRC calibration takes 6--74 minutes per model, $\Gamma_h$ estimation under one minute, and RWT activation 2--9 minutes, including diagnostics but excluding model loading.

\subsection{Compared Methods}
\label{app:baselines}
\paragraph{MambaMolt.} We retain the dense chunked scan during prefill and follow Algorithm~\ref{alg:decode} during decoding. Handoff uses exact SVD for perplexity and randomized SVD for retrieval and reasoning. GDN-1.3B uses BF16 PyTorch with exact SVD, stochastic rounding from handoff, unconditional reorthogonalization, a $2^{-19}$ residual suppression threshold on both sides, and no spectral clamping.

\paragraph{Baselines.} We recalibrate the official SketchSSM implementation per quantized checkpoint. DSQ-H8 without Efficient Selectivity Reconstruction (ESR) achieves a WikiText-2 perplexity of 14.38 on Mamba2-370M (reported: 14.26).

We reimplement PU with a rank-one bypass, five-step merge intervals, and INT4 groups of 128, adopting the PU paper's GDN settings for GDN (merge interval 15, $\varepsilon_L=0.50$, $\varepsilon_B=0.30$). With compression disabled, our GDN port of PU reproduces Dense outputs on the tested prefixes of four examples. We have not independently reproduced PU under its original evaluation conditions.

Since STEPQuant~\citep{stepquant2026} targets delta-rule layers, we evaluate it only on Qwen3.5 using its official WikiText-2 calibration with 32 FP16 pivot heads. Retrieval uses the official reconstruction, and reasoning uses a fused kernel matching the reference up to floating-point rounding.

\begin{table}[t]
\centering
\scriptsize
\setlength{\tabcolsep}{3pt}
\begin{tabular*}{\columnwidth}{@{\extracolsep{\fill}}l c c c c l@{}}
\toprule
Model & Rec.\,/\,Attn. & $H$ & $P$ & $N$ & Used in \\
\midrule
\multicolumn{6}{@{}l}{\textit{Mamba-2 hybrid}} \\
Nemotron-H 8B-R & 24 / 4 & 128 & 64 & 128 & P\,R\,M \\
Nemotron Nano 9B v2 & 27 / 4 & 128 & 80 & 128 & P\,R\,M\,E \\
Granite-4.0-H-Tiny & 36 / 4 & 48 & 64 & 128 & P \\
Nemotron-3-Nano-4B & 21 / 4 & 96 & 80 & 128 & G \\
Nemotron 3 Super 120B & 40 / 8 & 128 & 64 & 128 & E \\
\midrule
\multicolumn{6}{@{}l}{\textit{Gated DeltaNet hybrid}} \\
Qwen3.5 9B & 24 / 8 & 32 & 128 & 128 & P\,R\,M\,E \\
Qwen3.5 4B & 24 / 8 & 32 & 128 & 128 & G \\
\midrule
\multicolumn{6}{@{}l}{\textit{Pure Mamba-2}} \\
Mamba2-2.7B & 64 / 0 & 80 & 64 & 128 & G \\
\midrule
\multicolumn{6}{@{}l}{\textit{Pure GDN}} \\
GDN-1.3B & 24 / 0 & 8 & 256 & 256 & G \\
\bottomrule
\end{tabular*}
\caption{Models used for quality and efficiency evaluation. Rec./Attn.: number of recurrent and attention layers; $H$, $P$, $N$: recurrent heads per layer and state shape per head. Used in: P perplexity, R RULER, M reasoning, E efficiency, G Appendix~\ref{app:gen}.}
\label{tab:models}
\end{table}

\paragraph{State storage.} For quality evaluation, DSQ-H8 and PU store reconstructed values in FP16 and FP32, respectively (Table~\ref{tab:methods}). For efficiency measurements, DSQ-H8 uses packed INT8 codes with FP32 scales. PU's nominal storage peaks at 8.50 bits per state element on Qwen3.5 immediately before merging.

\begin{table}[t]
\centering
\scriptsize
\setlength{\tabcolsep}{3pt}
\begin{tabular}{@{}l p{3.85cm} c@{}}
\toprule
Method & Stored state per head & Bits$^{\dagger}$ \\
\midrule
Dense & $P\times N$, FP32 & 32 \\
SketchSSM ($\tilde{G}{=}8$ / 4) & full FP32 state + output sketch & 35.2--36.7 \\
DSQ-H8 & INT8 + state/channel scales & 8.5--8.8 \\
PU (LRB+BDR) & INT4 (groups of 128) + FP16 rank-1 bypass & 5.5--6.5 \\
STEPQuant (6 / 4-bit)$^{\ddagger}$ & INT + row/col scales, FP16 pivots & 6.58 / 4.58 \\
MambaMolt (r8) & \multirow{3}{=}{$U,V$ of rank $r$ in FP16 (SR), $\sigma$ in FP32} & 2.0--3.0 \\
MambaMolt (r4) & & 1.0--1.5 \\
MambaMolt (r2) & & 0.50--0.76 \\
\bottomrule
\end{tabular}
\caption{Recurrent state storage by method. $^{\dagger}$Stored bits per state element if packed, as a range over the four main models. HRC keeps the same average rank. PU bits are averaged over the merge interval. $^{\ddagger}$Qwen3.5 only; bits follow STEPQuant's own accounting.}
\label{tab:methods}
\end{table}

\subsection{Accuracy Evaluation}
\label{app:protocols}
\paragraph{Perplexity.} At 2K, we use all non-overlapping WikiText-2 test chunks (140--163, depending on the tokenizer) and the first 77 C4 validation chunks without a beginning-of-sequence token. At 20K, we use 14 WikiText-2 and 16 non-overlapping C4 streams of 20,481 tokens each (15 C4 streams for H-Tiny; 20,480 tokens per stream for Qwen3.5). We concatenate documents from the first C4 validation shard with blank lines and use serving kernels where supported.

The PCA baseline in Table~\ref{tab:ablation} uses per-head bases estimated from calibration data at memory-matched ranks of 10 for Nano and 16 for Qwen3.5, distinct from the token-128 basis in Appendix~\ref{app:drift}.

\paragraph{Retrieval.} We evaluate hybrids on the single type 3, multikey type 2, multivalue, and multiquery tasks using greedy decoding without reasoning (128-token limit). Pure recurrent models use single types 1 and 2 and multikey type 1 at 2K (50 samples per task, Table~\ref{tab:ruler-pure}). We use Transformers for Nemotron-H and Nano and vLLM for Qwen3.5 except for PU. RULER's default string matching awards partial credit for multiple targets.

\paragraph{Reasoning.} Nemotron-H and Nano use NeMo-Skills prompts with temperature 0.6, top-$p$ 0.95, and generation budgets of 32,768 and 65,536 tokens, respectively. Qwen3.5 uses temperature 1.0, top-$p$ 0.95, top-$k$ 20, a presence penalty of 1.5, and a 65,536-token budget. We count truncated responses as incorrect.

We average three samples per problem (eight for AIME 2025; \citealp{balunovic2025matharena}), using seed $i+1000s$ for problem $i$ and sample $s$. DSQ-H8, PU, and STEPQuant use one sample per problem (four for AIME), starting at $s=0$. All AIME ablations in Table~\ref{tab:ablation} use the same GPU model, vLLM 0.32.0, and sampling settings. No reported reasoning run incurred KV-cache preemption.

\begin{table*}[!t]
\centering
\footnotesize
\setlength{\tabcolsep}{3pt}
\renewcommand{\arraystretch}{1.1}
\begin{tabular}{@{}p{4.15cm}@{\hspace{3pt}}>{\raggedright\arraybackslash}p{1.4cm}*{2}{>{\centering\arraybackslash}p{\dimexpr(\textwidth-5.55cm-10\tabcolsep-33pt)/8\relax}}@{\hspace{10pt}}*{2}{>{\centering\arraybackslash}p{\dimexpr(\textwidth-5.55cm-10\tabcolsep-33pt)/8\relax}}@{\hspace{10pt}}*{2}{>{\centering\arraybackslash}p{\dimexpr(\textwidth-5.55cm-10\tabcolsep-33pt)/8\relax}}@{\hspace{10pt}}*{2}{>{\centering\arraybackslash}p{\dimexpr(\textwidth-5.55cm-10\tabcolsep-33pt)/8\relax}}@{}}
\toprule
 & & \multicolumn{4}{c}{Nemotron-H 8B-R (Mamba-2)} & \multicolumn{4}{c}{Granite-4.0-H-Tiny (Mamba-2)} \\
\cmidrule(lr){3-6}
\cmidrule(lr){7-10}
 & & \multicolumn{2}{c}{WikiText-2} & \multicolumn{2}{c}{C4} & \multicolumn{2}{c}{WikiText-2} & \multicolumn{2}{c}{C4} \\
\cmidrule(lr){3-4}
\cmidrule(lr){5-6}
\cmidrule(lr){7-8}
\cmidrule(lr){9-10}
Method & Eff.\ bits$^{\dagger}$ & 2K & 20K & 2K & 20K & 2K & 20K & 2K & 20K \\
\midrule
Dense (FP32) & 32 & 8.960 & 7.617 & 14.284 & 13.002 & 8.817 & 7.656 & 14.385 & 13.463 \\
\midrule
SketchSSM ($\tilde{G}{=}8$) & 36.1--36.7 & 9.047 & 7.714 & 14.386 & 13.123 & 8.990 & 7.855 & 14.578 & 13.672 \\
SketchSSM ($\tilde{G}{=}4$) & 35.2--36.0 & 9.143 & 7.830 & 14.483 & 13.238 & 9.223 & 8.074 & 14.812 & 13.931 \\
DSQ-H8 & 8.5--8.8 & \textbf{8.896} & \textbf{7.620} & 14.352 & 13.212 & \textbf{8.787} & 7.806 & 14.517 & 13.652 \\
PU (LRB+BDR) & 5.5--6.5 & 10.775 & 29.072 & 16.935 & 28.911 & 9.326 & 9.481 & 15.027 & 19.632 \\
\midrule
\textbf{MambaMolt (r8+HRC)} & 2.0--3.0 & 9.012 & 7.708 & \textbf{14.302} & \textbf{12.981} & 8.891 & \textbf{7.761} & \textbf{14.424} & \textbf{13.571} \\
\textbf{MambaMolt (r4+HRC)} & 1.0--1.5 & 9.036 & 7.726 & 14.316 & 12.989 & 9.014 & 7.893 & 14.549 & 13.719 \\
\textbf{MambaMolt (r2+HRC)} & 0.50--0.76 & 9.277 & 7.936 & 14.517 & 13.160 & 9.419 & 8.230 & 14.926 & 14.113 \\
\bottomrule
\end{tabular}
\caption{Decode-only perplexity ($\downarrow$) of the other two models, in the same setting as Table~\ref{tab:ppl} (8B-R: Nemotron-H 8B Reasoning-128K). \textbf{Bold}: best non-Dense method. $^{\dagger}$Stored bits per state element, as a range over the four models.}
\label{tab:ppl-app}
\label{tab:ppl-wiki-all}
\label{tab:ppl-c4}
\vspace{1.4em}
{\small
\setlength{\tabcolsep}{0pt}
\begin{tabular*}{\textwidth}{@{\extracolsep{\fill}}l c *{10}{c}@{}}
\toprule
 & & \multicolumn{3}{c}{Nemotron-3-Nano-4B} & \multicolumn{3}{c}{Qwen3.5-4B} & \multicolumn{2}{c}{Mamba2-2.7B} & \multicolumn{2}{c}{GDN-1.3B} \\
 & & \multicolumn{3}{c}{\footnotesize (Mamba-2 hybrid)} & \multicolumn{3}{c}{\footnotesize (Gated DeltaNet hybrid)} & \multicolumn{2}{c}{\footnotesize (pure Mamba-2)} & \multicolumn{2}{c}{\footnotesize (pure GDN)} \\
\cmidrule(lr){3-5}\cmidrule(lr){6-8}\cmidrule(lr){9-10}\cmidrule(lr){11-12}
 & & \multicolumn{2}{c}{Wiki} & C4 & \multicolumn{2}{c}{Wiki} & C4 & Wiki & C4 & Wiki & C4 \\
\cmidrule(lr){3-4}\cmidrule(lr){5-5}\cmidrule(lr){6-7}\cmidrule(lr){8-8}\cmidrule(lr){9-9}\cmidrule(lr){10-10}\cmidrule(lr){11-11}\cmidrule(lr){12-12}
Method & Bits & 2K & 8K & 2K & 2K & 8K & 2K & 2K & 2K & 2K & 2K \\
\midrule
Dense (FP32) & 32 & 14.353 & 23.428 & 18.089 & 10.620 & 9.637 & 14.536 & 9.317 & 13.046 & 10.318 & 13.440 \\
\midrule
SketchSSM ($\tilde{G}{=}8$) & 36.3--36.7 & 14.327 & 22.292 & 18.137 & 11.021 & 10.006 & 14.843 & \textbf{9.344} & \textbf{13.072} & -- & -- \\
SketchSSM ($\tilde{G}{=}4$) & 35.3--36.0 & 14.660 & 26.138 & 18.273 & 10.867 & \textbf{9.511} & 15.031 & 9.598 & 13.456 & -- & -- \\
DSQ-H8 & 8.3--8.8 & \textbf{13.895} & \textbf{15.871} & 18.380 & 10.778 & 10.055 & 15.308 & 9.409 & 13.193 & \textbf{10.366} & \textbf{13.452} \\
PU (LRB+BDR) & 5.5--6.5 & 15.027 & 16.941 & 20.108 & \textbf{10.638} & 9.668 & 14.920 & 9.867 & 13.632 & 10.696 & 13.625 \\
\midrule
\textbf{MambaMolt (r8+HRC)} & 1.0--3.0 & 14.507 & 24.291 & \textbf{18.120} & 10.876 & 9.950 & \textbf{14.608} & 9.491 & 13.312 & 11.644 & 14.595 \\
\textbf{MambaMolt (r4+HRC)} & 0.5--1.5 & 14.638 & 24.846 & 18.153 & 11.196 & 10.286 & 14.832 & 9.680 & 13.546 & 12.903 & 15.362 \\
\textbf{MambaMolt (r2+HRC)} & 0.25--0.76 & 15.091 & 26.859 & 18.477 & 12.312 & 10.582 & 15.523 & 10.325 & 14.136 & 16.480 & 17.265 \\
\bottomrule
\end{tabular*}
\caption{Decode-only perplexity ($\downarrow$) on additional hybrid and pure recurrent models, in the setting of Table~\ref{tab:ppl}. RWT follows Table~\ref{tab:rwt-calib}. \textbf{Bold}: best non-Dense method. --: not evaluated (Mamba2-2.7B diverges beyond its 2K training context; the official SketchSSM calibration supports keys up to 128 dimensions, whereas GDN-1.3B uses 256). Appendix~\ref{app:gen} details model-specific settings.}
\label{tab:ppl-more}
}
\end{table*}

\subsection{Efficiency Evaluation}
\label{app:effeval}
\paragraph{Measurement setup.} We use one NVIDIA RTX PRO 6000 Blackwell Server Edition (96\,GB) with packed NVFP4 weights, a 90\% GPU memory budget, and vLLM 0.32 (SketchSSM uses its vLLM 0.30 fork), enabling CUDA Graphs where supported. We measure 48 decoding steps after eight warm-up steps in a single run, excluding prefill. Concurrency is the mean number of active requests in each throughput run. Matched-batch comparisons use batch sizes near the maximum supported by all methods at both 2K and 8K inputs.

\paragraph{Implementation-specific settings.} Super reuses Nemotron-H's HRC allocation by cyclically mapping its 24 Mamba layers onto Super's 40. For Nano, we tune Dense's kernel configuration with vLLM's benchmark script. Where supported, SketchSSM captures CUDA Graphs per batch size to avoid padding. On Qwen3.5, batch size 560 exceeds vLLM's default capture limit of 512, so all methods run it without CUDA Graphs. At 2K, the KV block size difference between SketchSSM and Dense (2,224 vs.\ 2,048 tokens) can outweigh SketchSSM's additional state storage.

\paragraph{Latency and FLOP analysis.} The latency breakdown uses serial state-update measurements at 2K for both input lengths. Table~\ref{tab:ablation} separately reports median latency over three runs at $B{=}256$ (128-token prompts, 512 decoding steps). Estimates ($^\dagger$) use state-update times, extrapolating from one layer for full SVD. FLOP estimates assume the second Gram--Schmidt pass always runs.

\section{Additional Results}
\label{app:results}

\subsection{Additional Models and Architectures}
\label{app:ppl}
\label{app:c4}
\label{app:gen}
\paragraph{Perplexity on other hybrids.} On Nemotron-H and H-Tiny (Table~\ref{tab:ppl-app}), r8+HRC achieves the lowest C4 perplexity among compressed methods at both lengths, while DSQ-H8 remains competitive on WikiText-2.

\paragraph{Rank allocation.} At mean rank four, HRC narrows the 2K WikiText-2 perplexity gap to Dense relative to uniform allocation by 52\%, 45\%, 68\%, and 46\% on Nemotron-3-Nano-4B, Qwen3.5-4B, Mamba2-2.7B, and GDN-1.3B, respectively (uniform perplexities of 14.953, 11.675, 10.468, and 15.093; see Table~\ref{tab:ppl-more} for Dense and HRC).

\paragraph{Retrieval sensitivity.} Despite these gains, r4+HRC reduces retrieval accuracy from 78.67\% to 1.33\% on GDN-1.3B and from 55.33\% to 40.67\% on Mamba2-2.7B (Table~\ref{tab:ruler-pure}). Uniform rank 64 recovers GDN-1.3B accuracy to 74.67\%. Differences in model size, context length, and tasks limit comparisons with hybrids.

\paragraph{Model-specific details.} Dense Nemotron-3-Nano-4B degrades with decoding length (cumulative perplexity of 14.1 at 2K and 33.2 at 16K in a separate run). Dense Mamba2-2.7B, trained at 2K, diverges beyond approximately 3K tokens even with the reference implementation (443.6 at 8K), consistent with \citet{stuffedmamba2024}. We therefore omit its 8K results. GDN-1.3B uses $256\times256$ states, giving 1.0 and 0.5 effective bits per element at mean ranks eight and four. The rank cap of 15 applies only to HRC.

\subsection{Accuracy and Statistical Analysis}
\label{app:ruler}\label{app:reasoning}\label{app:effres}
\paragraph{Task accuracy.} Tables~\ref{tab:ruler-long-full}--\ref{tab:ruler-long-qwen} and \ref{tab:reasoning-full}--\ref{tab:reasoning-qwen} report per-task retrieval and reasoning results. On AIME 2025, our default configurations score above FP32 Dense on Nano (73.75\% vs.\ 72.50\%) but below it on Nemotron-H (32.08\% vs.\ 37.92\%) and Qwen3.5 (66.25\% vs.\ 74.17\%).

\paragraph{AIME ablations.} We evaluate the gains in Table~\ref{tab:ablation} using two-sided exact paired permutation tests on per-problem accuracies (30 problems, eight runs). HRC improves accuracy on Nano and Qwen3.5 ($p=0.002$ and $0.023$), with both gains remaining significant at 5\% after Holm correction across three tests. The additional gain from RWT on Qwen3.5 is not significant ($p=0.13$). Accuracy without and with RWT is 66.67\% and 65.83\% over four additional runs and 63.61\% and 66.11\% over all twelve ($p=0.19$).

\begin{table}[t]
\centering
\scriptsize
\setlength{\tabcolsep}{3pt}
\begin{tabular*}{\columnwidth}{@{\extracolsep{\fill}}lllrcr@{}}
\toprule
Model & Component & Streams & $\Delta$PPL (\%) & Improved & \multicolumn{1}{c@{}}{$p$} \\
\midrule
Nano 9B v2 & HRC & WikiText-2$^{\star}$ & $-3.6$ & 14/14 & 0.0001 \\
 &  & WikiText-2 & $-3.6$ & 12/12 & 0.0005 \\
 &  & C4 & $-1.9$ & 32/32 & $<$0.001 \\
\midrule
Qwen3.5 9B & HRC & WikiText-2$^{\star}$ & $+0.5$ & 8/14 & 0.67 \\
 &  & WikiText-2 & $+1.8$ & 4/12 & 0.21 \\
 &  & C4 & $-0.8$ & 32/32 & $<$0.001 \\
\cmidrule(l){2-6}
 & RWT & WikiText-2$^{\star}$ & $-0.1$ & 8/14 & 0.94 \\
 &  & WikiText-2 & $-3.0$ & 9/12 & 0.021 \\
 &  & C4 & $-0.7$ & 32/32 & $<$0.001 \\
\bottomrule
\end{tabular*}
\caption{Effect of HRC and RWT on 20K PPL (SR seed 0). $^{\star}$Streams of Table~\ref{tab:ablation}; others are additional, non-overlapping streams. $\Delta$PPL: corpus-level change from uniform allocation at the same mean rank (HRC) or from HRC alone (RWT). Improved: streams with lower mean NLL. $p$: two-sided sign-flip tests on per-stream mean NLL, uncorrected for multiplicity.}
\label{tab:ppl-var}
\end{table}

\paragraph{Perplexity variability.} Table~\ref{tab:ppl-var} adds further WikiText-2 validation and C4 streams. HRC lowers Nano's perplexity on every stream across all three sets. On Qwen3.5, both HRC and RWT lower perplexity on every C4 stream, but neither yields a significant change on the original WikiText-2 streams. On the additional WikiText-2 streams, only RWT yields a nominally significant reduction ($-3.0\%$, unadjusted $p=0.021$). Perplexity varies by at most 0.39\% across three SR seeds.

\paragraph{KL divergence across datasets.} KL divergence decreases on all 14 original WikiText-2 streams for HRC on both models and RWT on Qwen3.5. These gains extend to reasoning sequences. On four 24,576-token AIME 2026 traces generated by Dense with BF16 weights, HRC reduces KL divergence by 82\% on Nano and 38\% on Qwen3.5, with a further 30\% reduction from RWT on Qwen3.5.

\subsection{Kernel and Serving Performance}
\label{app:kernelperf}
\paragraph{Kernel overlap.} On Nano, overlapping factor updates with subsequent layers reduces r4+HRC decoding latency by 9.0\%, 4.2\%, and 2.3\% at batch sizes 1, 64, and 256, respectively (three paired runs with 128-token prompts, 512 decoding steps, and CUDA Graphs). The reduction remains below 1\% for uniform rank four before stabilization.

\paragraph{Serving overhead.} With 2K prompts, Nano r4+HRC increases prefill time by 32\,ms at batch size one, 5.1\% at eight, and 6.6\% at 32 (interleaved decoding, five-run medians after compilation, up to 32 sequences and 16,384 tokens per batch). At 4,096 sequences, it requires about 1.4\,GiB of decoder workspace, excluding stored factors, handoff temporaries, and peak initialization memory.

\subsection{Comparison with Concurrent Work}\label{app:rebasis}
\begin{figure}[t]
\centering
\includegraphics[width=\columnwidth]{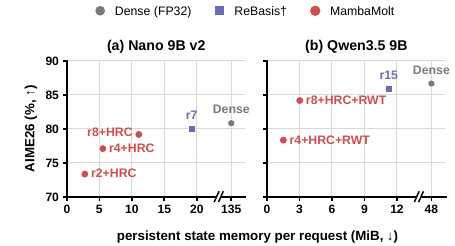}
\caption{AIME 2026 accuracy versus persistent state memory per request (BF16 weights, unquantized KV cache, 81,920-token budget), averaged over eight runs on Nano and four on Qwen3.5. $^{\dagger}$Our reimplementation, counting only the stored rank-$r$ state (Appendix~\ref{app:rebasis}).}
\label{fig:rebasis}
\end{figure}

Among concurrent approaches to low-rank state compression \citep{sinkstate2026,rebasis2026}, ReBasis also updates low-rank factors at every decoding step. ReBasis uses inverse iteration to discard the weakest direction, whereas MambaMolt performs a small core SVD with mixed-precision factor storage and head-wise rank allocation. We compare against our reimplementation of ReBasis.

\paragraph{Memory and accuracy.} On Nano and Qwen3.5, r8+HRC (with RWT on Qwen3.5) uses 42\% and 73\% less state memory than ReBasis-r7 and r15, respectively, with AIME 2026 accuracy lower by 0.83 and 1.67 points (Figure~\ref{fig:rebasis}). We count only the stored rank-$r$ state: 19.2\,MiB for ReBasis-r7 on Nano, versus 21.9\,MiB in \citet{rebasis2026}.

\paragraph{Memory- and rank-matched comparisons.} On the AIME 2026 traces in Appendix~\ref{app:effres}, Nano r8+HRC achieves a KL divergence of 0.0108 at approximately 11\,MiB per request, compared with 0.0294 for our memory-matched FP16+SR variant of ReBasis-r8. Retaining FP32 factors yields 0.0260 at 21.9\,MiB. At matched uniform ranks, the two methods' KL divergences differ by less than 5\% (e.g., 0.0303 vs.\ 0.0306 at rank eight on Qwen3.5). Lower KL divergence does not guarantee higher accuracy. On Nano, r4+HRC has lower KL divergence than ReBasis-r7 (0.0159 vs.\ 0.0340) but lower AIME 2026 accuracy (77.08\% vs.\ 80.00\%).

\begin{table*}[!tp]
\centering
\captionsetup{skip=3pt}
\scriptsize
\setlength{\tabcolsep}{1.5pt}
\renewcommand{\arraystretch}{1.02}
\begin{tabular}{@{}p{3.95cm}*{4}{>{\centering\arraybackslash}p{24pt}}@{\hspace{10pt}}*{4}{>{\centering\arraybackslash}p{24pt}}@{\hspace{10pt}}*{4}{>{\centering\arraybackslash}p{24pt}}@{}}
\toprule
\textbf{Nemotron-H 8B-R} & \multicolumn{4}{c}{16K} & \multicolumn{4}{c}{32K} & \multicolumn{4}{c}{64K} \\
\cmidrule(lr){2-5}
\cmidrule(lr){6-9}
\cmidrule(lr){10-13}
Method & MK & MV & MQ & Avg & MK & MV & MQ & Avg & MK & MV & MQ & Avg \\
\midrule
Dense (FP32) & 96.00 & 90.50 & 97.50 & 95.50 & 86.00 & 90.50 & 93.00 & 91.88 & 84.00 & 86.00 & 90.50 & 89.62 \\
\midrule
SketchSSM ($\tilde{G}{=}8$) & \textbf{96.00} & \textbf{94.50} & 97.00 & 96.38 & 86.00 & 87.00 & 93.00 & 91.00 & \textbf{84.00} & \textbf{89.00} & \textbf{92.00} & \textbf{90.75} \\
SketchSSM ($\tilde{G}{=}4$) & \textbf{96.00} & 89.50 & \textbf{98.50} & 95.50 & \textbf{88.00} & 88.00 & 93.00 & 91.75 & 82.00 & 86.50 & 90.00 & 89.12 \\
DSQ-H8 & \textbf{96.00} & 93.00 & \textbf{98.50} & 96.38 & 86.00 & 89.50 & \textbf{93.50} & 91.75 & \textbf{84.00} & 88.00 & 90.00 & 90.00 \\
PU (LRB+BDR) & \textbf{96.00} & 93.50 & 95.50 & 95.75 & 86.00 & \textbf{93.00} & 88.50 & 91.88 & \textbf{84.00} & 84.50 & 85.50 & 88.00 \\
\midrule
\textbf{MambaMolt (r8+HRC)} & \textbf{96.00} & \textbf{94.50} & 98.00 & \textbf{96.62} & 86.00 & 91.00 & 91.50 & 91.62 & \textbf{84.00} & 88.50 & 90.00 & 90.12 \\
\textbf{MambaMolt (r4+HRC)} & \textbf{96.00} & 93.00 & 97.50 & 96.12 & 86.00 & 89.50 & 91.50 & 91.25 & \textbf{84.00} & 87.00 & 88.50 & 89.38 \\
\textbf{MambaMolt (r2+HRC)} & \textbf{96.00} & 93.00 & 97.50 & 96.12 & \textbf{88.00} & 91.00 & 92.00 & \textbf{92.25} & 82.00 & 87.50 & 84.00 & 87.88 \\
\bottomrule
\end{tabular}
\caption{RULER per-task accuracy (\%) on Nemotron-H 8B (50 samples per task; setup in Appendix~\ref{app:protocols}). MK/MV/MQ: niah\_multikey\_2 / multivalue / multiquery; Avg.\ also includes niah\_single\_3. \textbf{Bold}: best non-Dense method.}
\label{tab:ruler-long-full}
\vspace{29pt}
\begin{tabular}{@{}p{3.95cm}*{4}{>{\centering\arraybackslash}p{24pt}}@{\hspace{10pt}}*{4}{>{\centering\arraybackslash}p{24pt}}@{\hspace{10pt}}*{4}{>{\centering\arraybackslash}p{24pt}}@{}}
\toprule
\textbf{Nemotron Nano 9B v2} & \multicolumn{4}{c}{16K} & \multicolumn{4}{c}{32K} & \multicolumn{4}{c}{64K} \\
\cmidrule(lr){2-5}
\cmidrule(lr){6-9}
\cmidrule(lr){10-13}
Method & MK & MV & MQ & Avg & MK & MV & MQ & Avg & MK & MV & MQ & Avg \\
\midrule
Dense (FP32) & 100.00 & 98.50 & 99.00 & 99.38 & 98.00 & 96.50 & 97.50 & 98.00 & 96.00 & 94.50 & 94.00 & 96.12 \\
\midrule
SketchSSM ($\tilde{G}{=}8$) & \textbf{100.00} & \textbf{100.00} & 97.50 & 99.38 & \textbf{98.00} & 96.50 & \textbf{97.50} & 98.00 & \textbf{98.00} & 93.50 & 92.00 & 95.88 \\
SketchSSM ($\tilde{G}{=}4$) & \textbf{100.00} & 97.50 & \textbf{98.50} & 99.00 & \textbf{98.00} & 94.50 & 97.00 & 97.38 & \textbf{98.00} & 94.00 & 92.50 & 96.12 \\
DSQ-H8 & \textbf{100.00} & 99.50 & 97.50 & 99.25 & \textbf{98.00} & 97.00 & \textbf{97.50} & 98.12 & 96.00 & 94.50 & 93.00 & 95.88 \\
PU (LRB+BDR) & \textbf{100.00} & 99.50 & \textbf{98.50} & \textbf{99.50} & \textbf{98.00} & \textbf{98.50} & \textbf{97.50} & \textbf{98.50} & 94.00 & \textbf{96.00} & 92.50 & 95.62 \\
\midrule
\textbf{MambaMolt (r8+HRC)} & \textbf{100.00} & 97.50 & 97.00 & 98.62 & \textbf{98.00} & 96.00 & 97.00 & 97.75 & 96.00 & 94.50 & \textbf{93.50} & 96.00 \\
\textbf{MambaMolt (r4+HRC)} & \textbf{100.00} & 96.50 & 97.00 & 98.38 & \textbf{98.00} & 95.00 & \textbf{97.50} & 97.62 & 96.00 & 94.00 & \textbf{93.50} & 95.88 \\
\textbf{MambaMolt (r2+HRC)} & \textbf{100.00} & 96.50 & 98.00 & 98.62 & \textbf{98.00} & 97.00 & 96.00 & 97.75 & \textbf{98.00} & \textbf{96.00} & 92.50 & \textbf{96.62} \\
\bottomrule
\end{tabular}
\caption{RULER per-task accuracy (\%) on Nemotron Nano 9B v2 (50 samples per task; setup in Appendix~\ref{app:protocols}). MK/MV/MQ: niah\_multikey\_2 / multivalue / multiquery; Avg.\ also includes niah\_single\_3. \textbf{Bold}: best non-Dense method.}
\label{tab:ruler-long-nano}
\vspace{29pt}
\begin{tabular}{@{}p{3.95cm}*{4}{>{\centering\arraybackslash}p{24pt}}@{\hspace{10pt}}*{4}{>{\centering\arraybackslash}p{24pt}}@{\hspace{10pt}}*{4}{>{\centering\arraybackslash}p{24pt}}@{}}
\toprule
\textbf{Qwen3.5 9B} & \multicolumn{4}{c}{16K} & \multicolumn{4}{c}{32K} & \multicolumn{4}{c}{64K} \\
\cmidrule(lr){2-5}
\cmidrule(lr){6-9}
\cmidrule(lr){10-13}
Method & MK & MV & MQ & Avg & MK & MV & MQ & Avg & MK & MV & MQ & Avg \\
\midrule
Dense (FP32) & 100.00 & 100.00 & 100.00 & 100.00 & 100.00 & 100.00 & 100.00 & 100.00 & 100.00 & 99.50 & 100.00 & 99.88 \\
\midrule
SketchSSM ($\tilde{G}{=}8$) & 100.00 & 100.00 & 100.00 & 100.00 & 100.00 & 100.00 & 100.00 & 100.00 & 100.00 & 100.00 & 100.00 & 100.00 \\
SketchSSM ($\tilde{G}{=}4$) & 100.00 & 100.00 & 100.00 & 100.00 & 100.00 & 99.50 & 100.00 & 99.88 & 100.00 & 100.00 & 100.00 & 100.00 \\
DSQ-H8 & 100.00 & 100.00 & 100.00 & 100.00 & 100.00 & 100.00 & 100.00 & 100.00 & 100.00 & 99.50 & 100.00 & 99.88 \\
STEPQuant (6-bit) & 100.00 & 100.00 & 100.00 & 100.00 & 100.00 & 100.00 & 100.00 & 100.00 & 100.00 & 99.50 & 100.00 & 99.88 \\
PU (LRB+BDR)$^{\ddagger}$ & 100.00 & 99.50 & 100.00 & 99.88 & 100.00 & 100.00 & 100.00 & 100.00 & 100.00 & 100.00 & 100.00 & 100.00 \\
STEPQuant (4-bit) & 100.00 & 100.00 & 100.00 & 100.00 & 100.00 & 100.00 & 100.00 & 100.00 & 100.00 & 100.00 & 100.00 & 100.00 \\
\midrule
\textbf{MambaMolt (r8+HRC)} & 100.00 & 99.00 & 100.00 & 99.75 & 100.00 & 99.50 & 100.00 & 99.88 & 100.00 & 99.50 & 100.00 & 99.88 \\
\textbf{MambaMolt (r4+HRC)} & 100.00 & 99.50 & 100.00 & 99.88 & 100.00 & 99.50 & 100.00 & 99.88 & 100.00 & 100.00 & 100.00 & 100.00 \\
\textbf{MambaMolt (r2+HRC)} & 100.00 & 99.50 & 100.00 & 99.88 & 100.00 & 100.00 & 100.00 & 100.00 & 100.00 & 100.00 & 100.00 & 100.00 \\
\bottomrule
\end{tabular}
\caption{RULER per-task accuracy (\%) on Qwen3.5 9B (50 samples per task; setup in Appendix~\ref{app:protocols}). MK/MV/MQ: niah\_multikey\_2 / multivalue / multiquery; Avg.\ also includes niah\_single\_3. \textbf{Bold}: best non-Dense method. $^{\ddagger}$PU: HF harness (no vLLM port).}
\label{tab:ruler-long-qwen}
\vspace{29pt}
\begin{tabular*}{\textwidth}{@{\extracolsep{\fill}}l ccccc @{\hspace{10pt}} ccccc@{}}
\toprule
\textbf{Pure SSM, 2K} & \multicolumn{5}{c}{Mamba2-2.7B (pure Mamba-2)} & \multicolumn{5}{c}{GDN-1.3B (pure GDN)} \\
\cmidrule(lr){2-6}
\cmidrule(lr){7-11}
Method & Bits & S1 & S2 & MK1 & Avg & Bits & S1 & S2 & MK1 & Avg \\
\midrule
Dense (FP32) & 32 & 100.00 & 36.00 & 30.00 & 55.33 & 32 & 100.00 & 100.00 & 36.00 & 78.67 \\
\midrule
MambaMolt (r64) & 24.3$^{\dagger}$ & 100.00 & 38.00 & 32.00 & 56.67 & 8.0 & 100.00 & 92.00 & 32.00 & 74.67 \\
MambaMolt (r32) & 12.1 & 100.00 & 34.00 & 30.00 & 54.67 & 4.0 & 98.00 & 60.00 & 20.00 & 59.33 \\
MambaMolt (r16) & 6.1 & 100.00 & 28.00 & 22.00 & 50.00 & 2.0 & 52.00 & 4.00 & 2.00 & 19.33 \\
MambaMolt (r8) & 3.0 & 100.00 & 24.00 & 12.00 & 45.33 & 1.0 & 0.00 & 0.00 & 0.00 & 0.00 \\
\textbf{MambaMolt (r8+HRC)} & 3.0 & 100.00 & 22.00 & 20.00 & 47.33 & 1.0 & 4.00 & 0.00 & 0.00 & 1.33 \\
MambaMolt (r4) & 1.5 & 94.00 & 0.00 & 2.00 & 32.00 & 0.5 & 0.00 & 0.00 & 0.00 & 0.00 \\
\textbf{MambaMolt (r4+HRC)} & 1.5 & 100.00 & 16.00 & 6.00 & 40.67 & 0.5 & 4.00 & 0.00 & 0.00 & 1.33 \\
\bottomrule
\end{tabular*}
\caption{RULER per-task accuracy (\%) of pure SSM models at 2K (50 samples per task; setup in Appendix~\ref{app:protocols}). S1/S2/MK1: niah\_single\_1 / single\_2 / multikey\_1. Bits: stored bits per state element. RWT follows Table~\ref{tab:rwt-calib}. $^{\dagger}$Full rank for Mamba2-2.7B ($P=64$), i.e., no truncation.}
\label{tab:ruler-pure}
\end{table*}

\begin{table*}[!t]
\centering
\captionsetup{skip=3pt}
\small
\renewcommand{\arraystretch}{0.93}
\setlength{\tabcolsep}{0pt}
\begin{tabular*}{\textwidth}{@{\extracolsep{\fill}}l c cc cc cc cc c@{}}
\toprule
\textbf{Nemotron-H 8B-R} & & \multicolumn{2}{c}{MATH-500} & \multicolumn{2}{c}{GPQA-Diamond} & \multicolumn{2}{c}{Minerva Math} & \multicolumn{2}{c}{AIME 2025} & Avg. \\
\cmidrule{3-4} \cmidrule{5-6} \cmidrule{7-8} \cmidrule{9-10} \cmidrule{11-11}
Method & Bits & Acc. & Tok. & Acc. & Tok. & Acc. & Tok. & Acc. & Tok. & Acc. \\
\midrule
Dense (FP32) & 32 & 92.20$_{\pm0.92}$ & 3.1k & 48.48$_{\pm2.31}$ & 6.7k & 43.75$_{\pm0.74}$ & 3.5k & 37.92$_{\pm6.89}$ & 12.9k & 55.59 \\
Dense (FP16) & 16 & 92.13$_{\pm0.42}$ & 3.3k & 46.80$_{\pm5.31}$ & 7.4k & 42.77$_{\pm0.21}$ & 3.7k & 35.83$_{\pm4.63}$ & 15.2k & 54.38 \\
\midrule
SketchSSM ($\tilde{G}{=}8$) & 36.48 & 91.40$_{\pm0.20}$ & 3.0k & 46.80$_{\pm1.46}$ & 6.3k & 43.01$_{\pm0.97}$ & 3.0k & 34.17$_{\pm2.36}$ & 12.4k & 53.85 \\
SketchSSM ($\tilde{G}{=}4$) & 35.45 & 90.47$_{\pm0.50}$ & 3.0k & 47.31$_{\pm0.58}$ & 6.2k & \textbf{43.75}$_{\pm0.97}$ & 3.0k & 27.50$_{\pm4.63}$ & 11.2k & 52.26 \\
DSQ-H8\rlap{$^\S$} & 8.75 & 91.80 & 5.1k & 41.41 & 15.0k & 43.01 & 5.6k & 27.50 & 23.2k & 50.93 \\
PU (LRB+BDR)\rlap{$^\S$} & 5.63 & 48.20 & 17.6k & 7.58 & 28.2k & 25.00 & 19.9k & 0.83 & 32.4k & 20.40 \\
\midrule
MambaMolt (r8 + HRC) & 3.03 & \textbf{93.00}$_{\pm0.00}$ & 3.2k & 47.81$_{\pm3.65}$ & 6.6k & 43.01$_{\pm0.97}$ & 3.4k & \textbf{35.42}$_{\pm3.54}$ & 12.4k & \textbf{54.81} \\
\textbf{MambaMolt (r4 + HRC)} & 1.52 & 92.53$_{\pm1.17}$ & 2.9k & \textbf{50.00}$_{\pm1.01}$ & 5.8k & 42.77$_{\pm0.77}$ & 3.1k & 32.08$_{\pm4.34}$ & 11.7k & 54.35 \\
MambaMolt (r2 + HRC) & 0.76 & 89.07$_{\pm0.31}$ & 3.0k & 47.14$_{\pm1.91}$ & 5.4k & 42.77$_{\pm0.42}$ & 3.2k & 27.92$_{\pm5.33}$ & 10.0k & 51.72 \\
\bottomrule
\end{tabular*}
\caption{Reasoning accuracy (\%) and mean generated tokens on Nemotron-H 8B (32K budget; truncated answers count as wrong; setup in Appendix~\ref{app:protocols}). Subscripts: std.\ across 3 sampling runs (8 for AIME 2025). Avg.: all four tasks. $^\S$Sample subset (App.~\ref{app:protocols}); truncated: DSQ-H8 5/18/4/61\%, PU 49/81/57/98\%.}
\label{tab:reasoning-full}
\vspace{29pt}

\begin{tabular*}{\textwidth}{@{\extracolsep{\fill}}l c cc cc cc cc c@{}}
\toprule
\textbf{Nemotron Nano 9B v2} & & \multicolumn{2}{c}{MATH-500} & \multicolumn{2}{c}{GPQA-Diamond} & \multicolumn{2}{c}{Minerva Math} & \multicolumn{2}{c}{AIME 2025} & Avg. \\
\cmidrule{3-4} \cmidrule{5-6} \cmidrule{7-8} \cmidrule{9-10} \cmidrule{11-11}
Method & Bits & Acc. & Tok. & Acc. & Tok. & Acc. & Tok. & Acc. & Tok. & Acc. \\
\midrule
Dense (FP32) & 32 & 98.27$_{\pm0.42}$ & 5.8k & 60.61$_{\pm1.34}$ & 13.5k & 47.30$_{\pm0.21}$ & 7.4k & 72.50$_{\pm6.84}$ & 24.3k & 69.67 \\
Dense (FP16) & 16 & 97.73$_{\pm0.42}$ & 6.5k & 60.77$_{\pm2.28}$ & 16.9k & 45.83$_{\pm0.93}$ & 8.1k & 73.75$_{\pm6.03}$ & 29.2k & 69.52 \\
\midrule
SketchSSM ($\tilde{G}{=}8$) & 36.11 & \textbf{97.73}$_{\pm0.23}$ & 6.0k & 57.74$_{\pm2.54}$ & 14.4k & 46.32$_{\pm0.64}$ & 7.5k & 72.92$_{\pm4.86}$ & 24.9k & 68.68 \\
SketchSSM ($\tilde{G}{=}4$) & 35.24 & 97.47$_{\pm0.23}$ & 6.6k & 59.09$_{\pm3.15}$ & 15.7k & 46.69$_{\pm1.68}$ & 8.0k & 71.67$_{\pm4.36}$ & 24.6k & 68.73 \\
DSQ-H8\rlap{$^\S$} & 8.65 & 86.80 & 15.9k & 42.42 & 36.8k & 46.32 & 21.3k & 17.50 & 59.4k & 48.26 \\
PU (LRB+BDR)\rlap{$^\S$} & 5.48 & 60.00 & 29.1k & 17.17 & 49.1k & 30.88 & 35.2k & 3.33 & 62.8k & 27.85 \\
\midrule
MambaMolt (r8 + HRC) & 2.63 & 97.67$_{\pm0.50}$ & 5.9k & \textbf{61.78}$_{\pm2.04}$ & 14.4k & \textbf{47.30}$_{\pm1.53}$ & 7.2k & \textbf{74.58}$_{\pm5.62}$ & 25.2k & \textbf{70.33} \\
\textbf{MambaMolt (r4 + HRC)} & 1.31 & 97.67$_{\pm0.31}$ & 6.3k & 58.92$_{\pm2.10}$ & 15.4k & 47.06$_{\pm1.33}$ & 7.7k & 73.75$_{\pm3.75}$ & 25.8k & 69.35 \\
MambaMolt (r2 + HRC) & 0.66 & 97.27$_{\pm0.64}$ & 7.3k & 59.93$_{\pm1.91}$ & 16.0k & 46.81$_{\pm1.18}$ & 8.3k & 68.33$_{\pm5.35}$ & 29.8k & 68.09 \\
\bottomrule
\end{tabular*}
\caption{Reasoning accuracy (\%) and mean generated tokens on Nemotron Nano 9B v2 (64K budget; truncated answers count as wrong; setup in Appendix~\ref{app:protocols}). Subscripts: std.\ across 3 sampling runs (8 for AIME 2025). Avg.: all four tasks. $^\S$Sample subset (App.~\ref{app:protocols}); truncated: DSQ-H8 13/34/14/83\%, PU 39/68/49/93\%.}
\label{tab:reasoning-nano}
\vspace{29pt} %
\centering
\small
\setlength{\tabcolsep}{0pt}
\begin{tabular*}{\textwidth}{@{\extracolsep{\fill}}l c cc cc cc cc c@{}}
\toprule
\textbf{Qwen3.5 9B} & & \multicolumn{2}{c}{MATH-500} & \multicolumn{2}{c}{GPQA-Diamond} & \multicolumn{2}{c}{Minerva Math} & \multicolumn{2}{c}{AIME 2025} & Avg. \\
\cmidrule{3-4} \cmidrule{5-6} \cmidrule{7-8} \cmidrule{9-10} \cmidrule{11-11}
Method & Bits & Acc. & Tok. & Acc. & Tok. & Acc. & Tok. & Acc. & Tok. & Acc. \\
\midrule
Dense (FP32) & 32 & 98.07$_{\pm0.46}$ & 10.5k & 74.75$_{\pm2.81}$ & 29.0k & 48.16$_{\pm0.64}$ & 12.2k & 74.17$_{\pm5.56}$ & 37.9k & 73.79 \\
Dense (FP16) & 16 & 98.13$_{\pm0.50}$ & 10.8k & 73.23$_{\pm1.01}$ & 30.6k & 47.18$_{\pm0.77}$ & 13.4k & 70.83$_{\pm5.27}$ & 39.9k & 72.35 \\
\midrule
SketchSSM ($\tilde{G}{=}8$) & 36.66 & 96.67$_{\pm0.12}$ & 12.2k & 72.39$_{\pm2.49}$ & 31.8k & 46.94$_{\pm0.42}$ & 14.5k & 59.58$_{\pm3.75}$ & 41.5k & 68.89 \\
SketchSSM ($\tilde{G}{=}4$) & 35.96 & 95.00$_{\pm0.69}$ & 12.3k & 69.87$_{\pm1.05}$ & 29.7k & \textbf{47.79}$_{\pm0.74}$ & 14.2k & 48.33$_{\pm3.09}$ & 43.4k & 65.25 \\
DSQ-H8\rlap{$^\S$} & 8.50 & 69.00 & 28.1k & 17.68 & 57.7k & 38.60 & 33.9k & 6.67 & 63.4k & 32.99 \\
STEPQuant (6-bit)\rlap{$^\S$} & 6.58 & 95.60 & 13.3k & 64.14 & 38.4k & \textbf{47.79} & 16.1k & 51.67 & 47.3k & 64.80 \\
PU (LRB+BDR)\rlap{$^\S$} & 6.50 & 60.80 & 31.3k & 7.58 & 62.4k & 31.25 & 40.4k & 1.67 & 64.4k & 25.32 \\
STEPQuant (4-bit)\rlap{$^\S$} & 4.58 & 59.60 & 34.4k & 15.15 & 59.7k & 35.66 & 40.2k & 4.17 & 64.6k & 28.64 \\
\midrule
\textbf{MambaMolt (r8 + HRC)} & 2.02 & \textbf{97.80}$_{\pm0.20}$ & 9.9k & \textbf{76.26}$_{\pm2.02}$ & 26.8k & 46.94$_{\pm1.39}$ & 10.8k & \textbf{66.25}$_{\pm5.18}$ & 38.5k & \textbf{71.81} \\
MambaMolt (r4 + HRC) & 1.01 & 93.07$_{\pm0.23}$ & 12.8k & 66.67$_{\pm0.51}$ & 32.8k & 46.45$_{\pm1.29}$ & 13.7k & 46.25$_{\pm3.75}$ & 47.0k & 63.11 \\
MambaMolt (r2 + HRC) & 0.50 & 82.00$_{\pm0.20}$ & 18.0k & 52.69$_{\pm1.91}$ & 35.0k & 44.36$_{\pm0.85}$ & 18.0k & 27.08$_{\pm3.30}$ & 52.5k & 51.53 \\
\bottomrule
\end{tabular*}
\caption{Reasoning accuracy (\%) and mean generated tokens on Qwen3.5 9B (64K budget; truncated answers count as wrong; setup in Appendix~\ref{app:protocols}). Subscripts: std.\ across 3 sampling runs (8 for AIME 2025). Avg.: all four tasks. $^\S$Sample subset (App.~\ref{app:protocols}); truncated: DSQ-H8 30/81/33/93\%, STEPQuant (6-bit) 4/29/4/48\%, PU 38/88/49/96\%, STEPQuant (4-bit) 40/83/41/96\%.}
\label{tab:reasoning-qwen}
\end{table*}

\end{document}